\documentclass[11pt,letterpaper]{article}
\usepackage[margin=1in]{geometry}
\usepackage{amsmath,amssymb,amsthm,bm}
\usepackage{algorithm,algpseudocode}
\usepackage{microtype}
\usepackage[backend=biber,style=numeric,sorting=none,maxbibnames=10]{biblatex}
\usepackage[hidelinks]{hyperref}
\usepackage{cleveref}
\makeatletter
\def\theHALG@line{\arabic{algorithm}.\arabic{ALG@line}}
\makeatother
\hypersetup{pdftitle={Optimization subject to Approachability},pdfauthor={Alireza AmaniHamedani and Neil Walton}}

\numberwithin{equation}{section}
\newtheorem{theorem}{Theorem}[section]
\newtheorem{lemma}[theorem]{Lemma}
\newtheorem{corollary}[theorem]{Corollary}
\newtheorem{proposition}[theorem]{Proposition}
\newtheorem{assumption}[theorem]{Assumption}
\theoremstyle{definition}
\newtheorem{remark}[theorem]{Remark}
\Crefname{assumption}{Assumption}{Assumptions}
\Crefname{algorithm}{Algorithm}{Algorithms}
\crefname{algorithm}{algorithm}{algorithms}
\newcommand{\bb}[1]{\mathbb{#1}}
\newcommand{\bs}[1]{\boldsymbol{#1}}

\newcommand{\R}{\mathbb{R}}
\newcommand{\ip}[2]{\left\langle #1,#2\right\rangle}
\newcommand{\dist}{\mathrm{dist}}
\newcommand{\Reg}{\mathcal{R}\!g}

\newcommand{\ex}[1]{{\mathbb E} \left[ #1 \right]}
\newcommand{\expar}[1]{{\mathbb E} [ #1 ]}

\begin{document}

\begin{center}
{\LARGE Optimization subject to Approachability\par}
\vspace{1em}
{\large Alireza AmaniHamedani}\\[-0.05em]
{\small Imperial College London, \href{mailto:a.amanihamedani@imperial.ac.uk}{a.amanihamedani@imperial.ac.uk}}\\[0.6em]
{\large Neil Walton}\\[-0.05em]
{\small Durham University, \href{mailto:neil.walton@durham.ac.uk}{neil.walton@durham.ac.uk}}
\end{center}

\begin{abstract}
We consider a repeated game with vector payoffs where one player aims to
minimize a convex function of the long-run average payoff while
approaching a feasible target set.
Given the adversarial nature of the optimization, the best the player can achieve is the optimal approachable level of the objective.
We call this problem optimization subject to approachability.

We combine online learning with scalar zero-sum games to guarantee asymptotic
optimality without knowing this level in advance. For a smooth objective without constraints, a gradient
method bounds objective excess by \(O((\log T)/T)\) with exact scalar
responses. With smooth objectives and constraints, combining two gradient
rules at different penalty levels bounds objective excess and constraint
violation by \(O(\sqrt{\log(T)/T})\), which is optimal up to a $\sqrt{\log (T)}$ factor.
These results reformulate Blackwell's classical theory of set approachability as
an optimization problem to find the optimal approachable level.
\end{abstract}

\section{Introduction}
Blackwell's theory of approachability begins with a fundamental
question about repeated games with vector payoffs: when can a player ensure
that their empirical average payoff converges to a prescribed target set,
irrespective of the opponent's actions? For closed convex targets, Blackwell
\cite{Blackwell1956} transformed this sequential convergence requirement into
a geometric condition expressed in terms of the supporting halfspaces of the
target. Moreover, his argument is constructive: directions that separate the current
average payoff from the target determine a sequence of scalar games whose
solutions steer the average payoff towards the target set.

This geometric viewpoint is foundational to online learning. Blackwell first
used approachability to construct what is now called a Hannan-consistent, or
no-regret, procedure
\cite{Blackwell1954}. Later work established their equivalence: regret
problems can be represented as approachability problems, while no-regret
algorithms can generate the directions used by approachability strategies
\cite{AbernethyBartlettHazan2011,Shimkin2016}.

Classical approachability is principally a feasibility theory: a
target set is specified in advance, and the question is whether it can be
approached. However, in many sequential decision problems, the target itself
is chosen according to an objective function. In particular, a player may wish to minimize a convex
function of the long-run average payoff subject to additional constraints, even
though that average is generated through interaction with an adaptive
opponent. Our
problem is then not merely to
approach a predefined set, but to determine the best performance level that can be
approached.

We call this problem \emph{optimization subject to approachability}
(OstA). Informally, we seek to
\begin{equation*}
\begin{alignedat}{2}
\text{minimize}\quad \ell(\bm r)\qquad &\text{subject to}\quad &&\text{approachability in the game } \bm r(\bm x,\bm y) \\
&\text{over} &&\bm r\in\mathcal C.
\end{alignedat}
\label{eq:informal-objective}
\tag{OstA.1}
\end{equation*}
Here, \(\ell\) is a convex function and \(\mathcal C\) is a convex set.
Sublevel sets make the idea precise. For each level \(\alpha\), let
\(\mathcal L_\alpha:=\{\bm r\in\mathcal C:\ell(\bm r)\leq\alpha\}\).
These sets are nested, and a lower objective level produces a smaller, more
demanding target. We therefore define the optimal approachable level by
\begin{equation*}
\alpha^\star
=
\inf\{\alpha:\mathcal L_\alpha\text{ is approachable}\}.
\label{eq:alphastar}
\tag{OstA.2}
\end{equation*}
Classical approachability asks if a set can be approached; OstA asks
for the infimum of the levels whose objective sublevel sets are approachable.
In this sense, approachability is a dynamic feasibility
constraint imposed by the repeated game. We develop algorithms that
do not require knowing $\alpha^\star$ in advance.

Blackwell's theorem reduces approachability to a family of
scalar games indexed by direction. For a fixed target, the classical
approachability strategy chooses
a steering direction that corrects the current average payoff. Henceforth,
we refer to this as the \emph{steering direction}. Following
Shimkin's online convex optimization (OCO) formulation \cite{Shimkin2016}, we view the choice of
this vector as an OCO step: the observed vector payoff
provides feedback to the OCO algorithm, which selects the next direction. In
OstA, the best target is not known in advance, so this direction must also
reflect the objective and constraints. We then choose a minimax
action in the selected direction. Thus, the OCO update chooses
the direction, while the scalar game chooses the response action.

Our main bound (\Cref{thm:unconstrained-regret}) splits the
objective error into two terms: the regret of the outer online algorithm and
the accumulated error of the inner scalar zero-sum game. Let
$\bar{\bm r}_T$ be the empirical average payoff after $T$ rounds,
$\Reg_T(\mathcal A)$ the cumulative regret of the outer OCO algorithm, and
$\zeta_t$ the error in solving the scalar game at round $t$. Our bound is
\[
\ell(\bar{\bm r}_T)-\alpha^\star
\leq
\frac{\Reg_T(\mathcal A)}{T}
+
\frac1T\sum_{t=1}^T\zeta_t.
\]
Thus, sublinear regret and vanishing average scalar response error give $\limsup_T\ell(\bar{\bm r}_T)\le\alpha^\star$ against every opponent. For example, when the objective is smooth, using Follow-the-Leader for OCO chooses the gradient
of the current average payoff as the next direction. The resulting
algorithm follows Blackwell's approachability method, augmented with a
Frank--Wolfe step for the optimization \cite{FrankWolfe1956}. With exact scalar
responses, this direct-gradient strategy bounds objective excess by
\(O((\log T)/T)\) (\Cref{thm:direct-gradient}).

For an approachable feasible set $\cal C$ that is defined by convex constraints, we solve the problem by adding Lagrange multipliers.
\Cref{sec:l2dg-fixed,sec:l2dg-multiscale} develop two methods for smooth
objectives and constraints. With exact scalar responses, the fixed budget
method bounds objective excess and constraint violation by
$O(((1+\log T)/T)^{1/3})$ (\Cref{cor:l2dg-fast}). Combining two budgets
improves both bounds to $O(\sqrt{\log T/T})$ for sufficiently accurate
scalar responses (\Cref{thm:l2dg-multiscale}).

The benchmark $\alpha^\star$ is the optimal worst-case asymptotic value for asymptotically feasible strategies. By Blackwell's characterization, any level strictly below $\alpha^\star$ has a non-approachable sublevel target. \Cref{prop:hard-instance} gives worst-case expected lower bounds of order $T^{-1/2}$.
However, as in online convex optimization, smoothness can yield faster rates: \Cref{thm:direct-gradient} gives a faster rate for smooth unconstrained objectives.

In conclusion, we formulate optimization over the objective sublevel sets a player
can approach against an adversary. This gives a benchmark for the best
objective level compatible with asymptotic feasibility. Our algorithms
guarantee this level asymptotically without knowing it in advance. They use online
optimization to select a steering direction
and a scalar zero-sum game to choose the response.
Together, these results extend Blackwell's theory from approaching
a prescribed set to optimizing over approachable targets, along with
finite-time bounds on its objective and constraint errors.

\subsection{Related literature}

We review Blackwell's approachability and its connection to online
optimization. We close with a discussion of their operations research
applications to scheduling, resource allocation, and revenue management.

\subsubsection{Blackwell approachability and adaptive decision making}

Blackwell introduced approachability in vector-valued games
\cite{Blackwell1956} and used it to construct a no-regret procedure
\cite{Blackwell1954}. Hannan gave a decision-theoretic foundation for
no-regret learning \cite{Hannan1957}.
\textcite{HartMasColell2000} linked regret matching to correlated
equilibrium and later generalized Blackwell's strategy to characterize
a wider class of Hannan-consistent procedures \cite{HartMasColell2001}.

\subsubsection{Extensions of Approachability and Minimax Solvers}

Classical work asks whether a prescribed target is approachable.
\textcite{Spinat2002} extended Blackwell's convex-set characterization to
arbitrary targets, and \textcite{Milman2006} studied the corresponding
condition in stochastic games. \textcite{MannorTsitsiklis2009} showed that
checking approachability can be NP-hard, even for singleton targets. The
extension we consider in the present setting makes the
feasibility question part of the optimization problem, by asking for the
smallest approachable set in a nested family of convex objective sublevel
sets.

Given the scalar payoff matrix $A_t$ of a finite game, Player~1
chooses a single mixed action $\bm x$ to use against every mixed action
$\bm y$ of Player~2. If the largest column payoff
$\max_j(\bm x^\top A_t)_j$ exceeds the smallest row payoff
$\min_i(A_t\bm y')_i$ by at most $\zeta_t$ for some mixed action $\bm y'$,
then $\bm x^\top A_t\bm y\le v(\bm\theta_t)+\zeta_t$ for every $\bm y$.
Several algorithms can solve these minimax problems, with
different iteration bounds. For example, the first-order method
Mirror--Prox reaches accuracy $\zeta$ in $O(1/\zeta)$ iterations
\cite{Nemirovski2004,JuditskyNemirovskiTauvel2011}.
For an overview of algorithms and complexity bounds for zero-sum
matrix games, see \cite{KarmarkarOCarrollSidford2025}.

\subsubsection{Approachability through regret and online optimization}

\textcite{AbernethyBartlettHazan2011} gave algorithmic reductions between
approachability and online linear optimization. Closest to the present
algorithms, \textcite{Shimkin2016} obtained steering directions for a fixed
target from an online convex optimization algorithm.
The possible rates depend on the game and target geometry \cite{PerchetMannor2013}, while
partial monitoring changes the attainable rate \cite{KwonPerchet2017}. The connection between approachability and regret minimization has also been exploited by Grand-Clément and Kroer \cite{grandclement2024} to develop parameter-free algorithms for convex–concave saddle-point problems.
Recent work shows that generic regret reductions need not preserve the best
instance-specific approachability rate \cite{DannEtAl2025}.
Unlike fixed-target OCO approaches, Fenchel duality here lets OstA
use gradient-based steering directions without projecting onto the unknown
optimal sublevel~set.

\subsubsection{Global objectives and optimal approachable targets}

Several papers move beyond one externally prescribed target.
\textcite{EvenDarEtAl2009} minimize a convex global cost relative to the best
static allocation for the realized loss sequence.
Bernstein and Shimkin's global-cost formulation uses an
opponent-dependent hindsight benchmark \cite{bernstein2015response}.
OstA instead targets the optimal worst-case approachable level.
This shifts the optimization from realized-sequence performance to a
guarantee against every opponent.

Agrawal and Devanur study a closely related problem in a stochastic bandit setting, optimizing a concave function of the average vector payoff subject to convex constraints \cite{devanur}. Their algorithms draw on connections between Blackwell’s approachability, online learning, and the Frank–Wolfe method. Their stochastic formulation admits a fixed feasible comparator, enabling constraint handling through a sequence of linearly constrained optimization problems. In contrast, OstA targets the optimal approachable level against an adaptive adversary and employs multiscale online learning to simultaneously control objective excess and constraint violation.

The closest earlier benchmark is due to
\textcite{MannorTsitsiklisYu2009}. For a linear reward with average convex
constraints, they define nested targets indexed by the reward level and show
that the largest approachable level equals a constrained minimax value. This
is a linear special case of our framework.
The optimal-level characterization is already present for linear
rewards under average constraints. OstA extends this formulation to general
convex objectives of the average vector payoff and provides explicit
finite-time guarantees for objective excess and constraint violation
without requiring the optimal level as an input.

\subsubsection{Constraints and rates}

Long-term constraints also appear in online convex optimization.
\textcite{MahdaviJinYang2012} trade regret against cumulative violation of
constraints on the learner's decisions. OstA instead constrains the
empirical vector payoff and compares with the smallest approachable objective
level. \textcite{FournierEtAl2021} impose a different, pathwise requirement:
every finite-time average must remain in an open constraint set while a fixed
target is approached. OstA requires asymptotic feasibility and optimizes the target level.

The multiscale online-learning method of Bubeck et al.
\cite{bubeck2019multi} is central to our constrained optimization approach.
We adapt it to combine smooth penalty-gradient strategies with different
multiplier budgets through a common scalar game. This yields simultaneous
near-square-root bounds for objective excess and constraint violation
against adaptive opponents, and the lower bound on expected violation leaves a factor of order $\sqrt{\log T}$ even for smooth constraints.

\subsubsection{Applications in Operations Research}

Repeated resource allocation and scheduling decisions arise in many service
systems, where each decision affects long-run performance and resource use.
Revenue management is a leading example: in online advertising, and in hotel
and airline operations, a decision-maker repeatedly allocates limited
resources to requests from an uncertain environment
\cite{balseiro2021regularized,BalseiroLuMirrokni2022}. Related problems
include the fair allocation of public resources \cite{manshadi2023fair},
dynamic pricing with demand learning
\cite{MiaoWangZhang2026,chen2026utility}, ambulance deployment
\cite{lodi2024fairness}, and food donation \cite{lee2025offer}. These works mainly use online
convex optimization and primal--dual methods under stochastic or adversarial
inputs \cite{BalseiroLuMirrokni2022,balseiro2021regularized,GaoEtAl2024},
or competitive analysis of online algorithms \cite{lee2025offer}. Another related approach has been utility-based scheduling which selects schedules
using the current average payoff \cite{Stolyar2005Gradient,
Stolyar2005GPD,AndrewsQianStolyar2005}.

OstA gives a complementary, game-theoretic model of these problems. Player~1
chooses the allocation or pricing decision, Player~2 represents demand or
arrivals chosen by an adversary, and the vector payoff records per-period
rewards and resource consumption. Budgets or service-level targets on
long-run averages define $\mathcal C$, and $\ell$ is a convex function of
the average payoff. Since $\ell$ need not be linear, it can encode
objectives that depend on the long-run allocation as a whole, such as
fairness across customer groups \cite{balseiro2021regularized} or the
utility of average throughput in the scheduling models discussed above
\cite{Stolyar2005Gradient}. These works
illustrate Operations Research settings in which long-run objectives and
constraints can motivate an approachability model.

\subsection{Organization}

The rest of the paper is organized as follows. \Cref{sec:problem} formulates OstA. \Cref{sec:unconstrained} treats the unconstrained case, first with a general online optimization reduction and then a faster gradient method under smoothness. \Cref{sec:constrained} develops fixed-budget and multi-scale direct gradient algorithms for the constrained problem. Finally, Section~\ref{sec:lower-bound} establishes performance lower bounds.

\section{Problem formulation}\label{sec:problem}
 We describe the repeated-game model
and Blackwell's approachability condition, formulate OstA through its
optimal approachable level, and give the constraint violation
representation.
\subsection{Mathematical preliminaries}
\label{sec:math-prelim}

We use the Euclidean norm $\|\bm z\|:=\sqrt{\ip{\bm z}{\bm z}}$ and write
$\dist(\bm z,D):=\inf_{\bm z'\in D}\|\bm z-\bm z'\|$ for the distance to a
nonempty set $D$. We also write $[a]_+:=\max\{a,0\}$ for the positive part
of a scalar. For a finite convex function $f:\R^d\to\R$, its Fenchel
conjugate is $f^*(\bm s):=\sup_{\bm z\in\R^d}
\{\ip{\bm s}{\bm z}-f(\bm z)\}$, and $\partial f(\bm z)$ denotes its
subdifferential. Fenchel's inequality gives
$\ip{\bm s}{\bm z}\le f(\bm z)+f^*(\bm s)$, with equality if and only if
$\bm s\in\partial f(\bm z)$; see \cite{Rockafellar1970}.
For a nonempty compact set $K\subseteq\R^d$, define $\Theta_f(K)$ as the
convex hull of $\bigcup_{\bm z\in K}\partial f(\bm z)$. Since $f$ is finite
and convex, $\Theta_f(K)$ is nonempty, compact, and convex, and $f^*$ is
finite and bounded on this set. Fenchel equality then gives
\begin{equation}
f(\bm z)=
\max_{\bm s\in\Theta_f(K)}
\left\{
\ip{\bm s}{\bm z}-f^*(\bm s)
\right\},
\qquad \bm z\in K.
\label{eq:compact-fenchel}
\end{equation}
A single compact set of dual directions therefore represents $f$ at every point of $K$.

\subsection{Approachability}

Let $\mathcal X\subseteq\R^n$ and
$\mathcal Y\subseteq\R^m$ be nonempty compact convex action sets of
players 1 and 2, respectively, and let
$\bm r:\mathcal X\times\mathcal Y\to\R^d$ be a continuous
bi-affine vector payoff map, meaning that it is affine in each action
separately. Let ${\cal R} = {\sf conv}(\{ r(x,y): x \in {\cal X}, y \in {\cal Y} \})$ denote the convex hull of all possible payoffs. The set $\mathcal R$ is compact and convex. We consider discrete time, with rounds indexed by
$t=1,2,\ldots$. At each round $t$, Player 1 chooses
$\bm{x}_t\in\mathcal X$ based on the observed past history. Player 2 may
observe both this history and $\bm{x}_t$ before choosing
$\bm{y}_t\in\mathcal Y$. The vector payoff
$\bm r(\bm{x}_t,\bm{y}_t)$ is then realized. We are interested in
the empirical average payoff vector
\[
\bar{\bm r}_T:=\frac1T\sum_{t=1}^T \bm r(\bm{x}_t,\bm{y}_t).
\]
A strategy for player 1 is a sequence of decision rules, where the action at
each round may depend on the history of past actions and observed payoffs, as
well as on independent internal randomness. We assume full monitoring:
after each round, both players observe the past actions and realized payoff.
Strategies for player 2 are defined analogously, and both players may use
internal randomness.

A set $\mathcal D\subseteq\R^d$ is \emph{approachable} if
player 1 has a strategy such that, against every strategy of player 2,
\begin{equation*}
\dist(\bar{\bm r}_T,\mathcal D)\longrightarrow 0
\qquad\text{as }T\to\infty.
\end{equation*}
When strategies are randomized, convergence in this definition is
understood almost surely.

For $\bm\theta\in\R^d\setminus\{\bm 0\}$ and $b\in\R$, write
$\mathcal H_{\bm\theta,b}:=\{\bm z\in\R^d:\ip{\bm\theta}{\bm z}\leq b\}$ for the
corresponding closed halfspace. The following halfspace form of Blackwell's theorem characterizes
approachability of closed convex sets.
\begin{theorem}[Blackwell's approachability theorem \cite{Blackwell1956}]
\label{thm:blackwell}
A nonempty closed convex set $\mathcal D\subseteq\R^d$ is approachable if and only if
\begin{equation*}
\forall\,\mathcal H_{\bm\theta,b}\supseteq\mathcal D,\qquad
\forall\,\bm{y}\in\mathcal Y,\qquad
\exists\,\bm{x}\in\mathcal X
\quad\text{such that}\quad
\bm r(\bm{x},\bm{y})\in\mathcal H_{\bm\theta,b}.
\label{eq:blackwell-halfspace}
\tag{Apr.2}
\end{equation*}
\end{theorem}
The halfspace condition has a natural interpretation in terms of
scalar zero-sum games. For each halfspace $\mathcal H_{\bm\theta,b}$ containing
$\mathcal D$, consider the game with scalar payoff
$\ip{\bm\theta}{\bm r(\bm x,\bm y)}$, which Player 1 minimizes and Player 2
maximizes. By the minimax theorem, Blackwell's condition is equivalent to
requiring that Player 1 can guarantee a payoff of at most $b$ in each such
game, regardless of Player 2's action.

\begin{remark}[Functional form of Blackwell's theorem]
\label{rem:functional-blackwell}
For later use, we represent the above condition, \eqref{eq:blackwell-halfspace}, in a more functional form.
For any set $\mathcal D\subseteq\R^d$, define the support function and scalar
game value by
\[
h_{\mathcal D}(\bm\theta):=\max_{\bm z\in\mathcal D}\ip{\bm\theta}{\bm z},
\qquad
v(\bm\theta):=\min_{\bm{x}\in\mathcal X}\max_{\bm{y}\in\mathcal Y}
\ip{\bm\theta}{\bm r(\bm{x},\bm{y})}.
\]
(by convention, $h_{\emptyset}(\bm\theta):=-\infty$)
By the minimax theorem, the value $v(\bm\theta)$ can also be expressed as
$v(\bm\theta) = \max_{\bm{y}\in\mathcal Y} \min_{\bm{x}\in\mathcal X}
\ip{\bm\theta}{\bm r(\bm{x},\bm{y})}$.
In this notation, $\mathcal D$ is approachable if and only if
\begin{equation*}
v(\bm\theta)\leq h_{\mathcal D}(\bm\theta)
\qquad\forall\,\bm\theta\in\R^d.
\label{eq:blackwell}\tag{Apr.3}
\end{equation*}
Henceforth, we call $\bm\theta$ the \emph{steering direction} of the
vector game, and refer to any minimizer $\bm x^\star\in\arg\min_{\bm x\in\mathcal X}
\max_{\bm y\in\mathcal Y}\ip{\bm\theta}{\bm r(\bm x,\bm y)}$ as an \emph{exact
minimax response} to that steering direction.
\end{remark}
\subsection{Optimization subject to approachability (OstA)}

We now formalize OstA. Let $\mathcal C\subseteq\R^d$ be nonempty, closed, and convex, and
let $\ell:\R^d\to\R$ be a finite and convex loss function.
 Since
$\mathcal R$ is compact, define
$\ell_{\min} := \min_{\bm z\in\mathcal R}\ell(\bm z)$.

Recall that
$\mathcal L_\alpha=\{\bm r\in\mathcal C:\ell(\bm r)\leq\alpha\}$ is the
target associated with level $\alpha$. Since $\ell$ is continuous and convex
and $\mathcal C$ is closed and convex, every nonempty $\mathcal L_\alpha$ is
closed and convex. OstA therefore asks for the infimum of the levels whose
targets are approachable.
Throughout the constrained analysis we assume that $\mathcal C$ is
approachable. This is equivalent to the existence of a finite approachable
level.
The resulting value $\alpha^\star$, defined in
\eqref{eq:alphastar}, is the optimal approachable level.

Using the functional form of Blackwell's theorem in
\eqref{eq:blackwell}, we can equivalently write the optimal approachable
level as
\begin{equation*}
\alpha^\star
=
\inf
\left\{
\alpha\in\R:
v(\bm\theta)\leq h_{\mathcal L_\alpha}(\bm\theta)
\quad
\forall\,\bm\theta\in\R^d
\right\}.
\end{equation*}
Thus, OstA can be viewed as finding the infimum of the objective levels whose
sublevel sets satisfy Blackwell's condition in every direction. If
$\mathcal L_\alpha=\emptyset$, the condition fails automatically because
$v(\bm\theta)$ is finite while $h_{\mathcal L_\alpha}(\bm\theta)=-\infty$.
We measure the performance of our algorithms in terms of approachability of $\cal L_{\alpha^*}$ through the \emph{objective excess}
$\ell(\bar r_T) - \alpha^*$.

We say that an algorithm solves OstA if, against every
strategy of Player 2, it guarantees the optimal approachable
level asymptotically and, in the constrained setting, is asymptotically
feasible. Formally, we require
\begin{align*}
\limsup_{T\to\infty}\ell(\bar{\bm r}_T)&\leq\alpha^\star,
\end{align*}
and, if the problem is constrained, we must also have
\begin{align*}
\limsup_{T\rightarrow\infty} \, \dist(\bar{\bm r}_T,\mathcal C)&=0.
\end{align*}
Our algorithms achieve these guarantees without
requiring knowledge of the optimal approachable level
$\alpha^\star$. We first consider the unconstrained
problem, leaving the detailed treatment of constraints
to Section~\ref{sec:constrained}.

\section{Online Methods for Unconstrained OstA}\label{sec:unconstrained}

We begin with the unconstrained case, where
$\mathcal C=\mathbb R^d$. Our reduction uses an online convex optimization
subroutine to select directions for the scalar games.

\subsection{General online algorithm}

For a fixed horizon $T$, consider an online convex
optimization algorithm $\mathcal A$ that selects decisions
$\theta_t\in\Theta$, where $\Theta$ is a convex decision set, and incurs
convex losses $f_1,\ldots,f_T$. Its pathwise regret is defined as
\begin{align*}
\Reg_T(\mathcal A)
:=
\sum_{t=1}^T f_t(\theta_t)
-
\min_{\theta\in\Theta}\sum_{t=1}^T f_t(\theta) \ .
\end{align*}
We refer to the OCO decisions $\theta_t$ as steering directions in
the scalar games.

\paragraph{Algorithm.} The main result of this section is \Cref{alg:general-unconstrained-reward}. The algorithm uses an OCO routine $\cal A$ with decision set $\Theta_0:=\Theta_\ell(\mathcal R)$, as defined in Section~2.1. The OCO decisions determine the steering directions. This approach has been similarly used by Agarwal and Devanur in a stochastic bandit setup \cite{devanur}.

\begin{algorithm}[h]
\caption{Unconstrained optimization}
\label{alg:general-unconstrained-reward}
\begin{algorithmic}[1]
\For{\(t=1,2,\ldots,T\)}
    \State OCO algorithm ${\cal A}$ selects decision $\bm\theta_t \in \Theta_0$.\label{line:next-direction}
    \State Choose $\bm x_t\in {\cal X}$ such that
\begin{equation}
\max_{\bm y\in {\cal Y}}\ip{\bm\theta_t}{\bm r(\bm x_t,\bm y)}\le v(\bm\theta_t)+\zeta_t \ ,  \quad \text{where $\zeta_t\ge0$ is the scalar response error.}
\label{eq:unconstrained-oracle}
\end{equation}
\State Observe $y_t$ and $\bm r_t=\bm r(x_t,y_t)$, then reveal the convex OCO loss
    \begin{equation}
        f_t(\bm\theta):=\ell^*(\bm\theta)-\ip{\bm\theta}{\bm r_t}. \label{eq:unconstrained-ocoloss}
    \end{equation}
\EndFor
\end{algorithmic}
\end{algorithm}
Equation \eqref{eq:unconstrained-oracle} gives the scalar response rule for steering direction $\bm\theta_t$.

\paragraph{Analysis.}
Before proving our main result, \Cref{thm:unconstrained-regret},
we establish two properties of the underlying reduction. The significance
of the lemma below is that scalar responses provide a guarantee relative
to the optimal approachable level, even though the algorithm does not know
this level. This is one of the key insights required to reduce OstA to online
convex optimization.

\begin{lemma}
\label{lem:scalar-game-certificate}
i) For every $\bm\theta\in\Theta_0$,
\(
v(\bm\theta)-\ell^*(\bm\theta)\le\alpha^\star.
\)
ii) If Player 1 selects $\bm x_t$ such that
$\max_{\bm y\in\mathcal Y}\ip{\bm\theta}{\bm r(\bm x_t,\bm y)}
\le v(\bm\theta)+\zeta_t$, then for every $\bm y_t\in\mathcal Y$ the
realized payoff $\bm r_t=\bm r(\bm x_t,\bm y_t)$ satisfies
\[
\ip{\bm\theta}{\bm r_t}-\ell^*(\bm\theta)\le\alpha^\star+\zeta_t.
\]
\end{lemma}

\begin{proof}
i)
Fix $\alpha>\alpha^\star$. By \eqref{eq:alphastar} and the nesting
of the sublevel sets, $\mathcal L_\alpha$ is approachable. The
characterization in \Cref{rem:functional-blackwell}, \eqref{eq:blackwell}, gives
$v(\bm\theta)\le h_{\mathcal L_\alpha}(\bm\theta)$. For each
$\bm z\in\mathcal L_\alpha$, Fenchel's inequality gives
$\ip{\bm\theta}{\bm z}-\ell^*(\bm\theta)\le\ell(\bm z)\le\alpha$.
Taking the supremum over $\bm z\in\mathcal L_\alpha$ gives
\[
v(\bm\theta)-\ell^*(\bm\theta)
\le h_{\mathcal L_\alpha}(\bm\theta)-\ell^*(\bm\theta)
\le\alpha.
\]
Letting $\alpha\downarrow\alpha^\star$ proves the first assertion. ii) The second then
follows by the same logic with the
guarantee on $\bm x_t$ for the chosen $\bm\theta$.
\end{proof}

 The next lemma shows
that the average loss is exactly the best fixed direction in hindsight, which
motivates using an OCO algorithm to select directions.

\begin{lemma}
\label{lem:best-fixed-certificate}
For any realized sequence $\bm r_1,\ldots,\bm r_T\in\mathcal R$
with average $\bar{\bm r}_T$, the losses $f_t(\bm\theta)$ in
\eqref{eq:unconstrained-ocoloss}
satisfy
\begin{equation*}
\ell(\bar{\bm r}_T)
=\max_{\bm\theta\in\Theta_0}\frac1T\sum_{t=1}^T
  \bigl[\ip{\bm\theta}{\bm r_t}-\ell^*(\bm\theta)\bigr]
=-\frac1T\min_{\bm\theta\in\Theta_0}\sum_{t=1}^T f_t(\bm\theta).
\end{equation*}
\end{lemma}
\begin{proof}
For a fixed $\bm\theta\in\Theta_0$, linearity in the payoff gives
$\frac1T\sum_{t=1}^T\bigl[\ip{\bm\theta}{\bm r_t}-\ell^*(\bm\theta)\bigr]
=\ip{\bm\theta}{\bar{\bm r}_T}-\ell^*(\bm\theta)$.
Since $\mathcal R$ is convex, $\bar{\bm r}_T\in\mathcal R$, and the maximum
over $\Theta_0$ is $\ell(\bar{\bm r}_T)$ by the Fenchel representation
\eqref{eq:compact-fenchel}. Changing signs gives the expression in terms of
$f_t$.
\end{proof}

We now combine the above lemmas to bound the objective excess of the average payoff in terms of the OCO regret and the scalar response error. This gives a general reduction from OstA to online convex optimization.

\begin{theorem}\label{thm:unconstrained-regret}
For every $T$, \Cref{alg:general-unconstrained-reward} satisfies
\begin{equation*}
\ell(\bar{\bm r}_T)-\alpha^\star
\le \frac{\Reg_T({\cal A})}{T}
+\frac1T\sum_{t=1}^T\zeta_t .
\end{equation*}
\end{theorem}

\begin{proof}
By the Fenchel dual representation in
\Cref{lem:best-fixed-certificate} and the definition of regret,
\begin{align*}
\ell(\bar{\bm r}_T)-\alpha^\star
&=-\frac1T\min_{\bm\theta\in\Theta_0}
  \sum_{t=1}^T f_t(\bm\theta)-\alpha^\star\\
&=\left[
  \frac1T\sum_{t=1}^T f_t(\bm\theta_t)
  -\frac1T\min_{\bm\theta\in\Theta_0}
  \sum_{t=1}^T f_t(\bm\theta)
  \right]
  -\frac1T\sum_{t=1}^T f_t(\bm\theta_t)
  -\alpha^\star\\
&=\frac{\Reg_T(\mathcal A)}{T}
  +\frac1T\sum_{t=1}^T
  \bigl[
    \ip{\bm\theta_t}{\bm r_t}
    -\ell^*(\bm\theta_t)
    -\alpha^\star
  \bigr]\\
&\le
  \frac{\Reg_T(\mathcal A)}{T}
  +\frac1T\sum_{t=1}^T\zeta_t .
\end{align*}
The inequality follows from \Cref{lem:scalar-game-certificate}
and the minimax guarantee
\eqref{eq:unconstrained-oracle}.
\end{proof}

Standard OCO algorithms guarantee regret
$\Reg_T(\mathcal A)=O(\sqrt{T})$; see, for example,
\cite{Hazan2022OCO}.
\Cref{thm:unconstrained-regret} gives
\[
\ell(\bar{\bm r}_T)-\alpha^\star\le O(T^{-1/2}),
\]
provided that
$\sum_{t=1}^T\zeta_t=O(\sqrt{T})$.
This is the standard convergence rate for general convex
losses.

\subsection{Blackwell--Frank--Wolfe algorithm}

When $\ell$ is differentiable, we select the steering direction directly from the gradient at the current average payoff, $\nabla\ell(\bar{\bm r}_{t-1})$. This gives the following Blackwell--Frank--Wolfe algorithm.

Its structure is analogous to Frank--Wolfe
\cite{FrankWolfe1956}: the gradient determines a linear optimization
direction, and the resulting payoff is incorporated into the running average
with step size $1/t$. Unlike standard Frank--Wolfe, the linear minimization
step is replaced by a scalar minimax game, with a direction in the form
considered by Blackwell.

\begin{algorithm}[H]
\caption{Blackwell--Frank--Wolfe Algorithm}
\label{alg:direct-gradient}
\begin{algorithmic}[1]
\State Choose \(\bm x_1\in{\cal X}\) arbitrarily. After observing \(\bm y_1\), set\hspace{1.25em}
\(\displaystyle \bm r_1:=\bm r(\bm x_1,\bm y_1)
\allowbreak\quad \bar{\bm r}_1:=\bm r_1.\)
\For{\(t=2,3,\ldots\)}
    \State Set the steering direction\hspace{1.25em}
    \(\displaystyle\bm\theta_t:=\nabla\ell(\bar{\bm r}_{t-1})\).

    \State Choose \(\bm x_t\in{\cal X}\) such that\hspace{1.25em}
    \(\displaystyle
    \max_{\bm y\in{\cal Y}}
    \langle\bm\theta_t,\bm r(\bm x_t,\bm y)\rangle
    \leq v(\bm\theta_t),\allowbreak\quad
    v(\bm\theta):=
    \min_{\bm x\in{\cal X}}
    \max_{\bm y\in{\cal Y}}
    \langle\bm\theta,\bm r(\bm x,\bm y)\rangle.\)

    \smallskip
    \State Play \(\bm x_t\). After observing \(\bm y_t\), set\hspace{1.25em}
    \(\displaystyle
    \bm r_t:=\bm r(\bm x_t,\bm y_t),\allowbreak\quad
    \bar{\bm r}_t:=\frac{t-1}{t}\bar{\bm r}_{t-1}
    +\frac1t\bm r_t.\)
\EndFor
\end{algorithmic}
\end{algorithm}

\begin{theorem}[Blackwell--Frank--Wolfe]
\label{thm:direct-gradient}
Suppose
 that $\ell$ is convex, differentiable and has an $L$-Lipschitz
gradient on ${\cal R}$,
\Cref{alg:direct-gradient} satisfies
\[
\ell(\bar{\bm r}_T)-\alpha^\star
\leq
O\left(\frac{\log T}{T}\right).
\]
\end{theorem}

\begin{proof}
Let $\Delta_{\cal R}:=\sup_{\bm z,\bm z'\in{\cal R}}\|\bm z-\bm z'\|$. Fix
$\alpha>\alpha^\star$, and write
$\bm\theta_t=\nabla\ell(\bar{\bm r}_{t-1})$. Exact minimax responses and
the criterion in \Cref{rem:functional-blackwell}, namely \eqref{eq:blackwell}, give
$
\ip{\bm\theta_t}{\bm r_t}\leq h_{\mathcal L_\alpha}(\bm\theta_t).
$
For every $\bm z\in \mathcal L_\alpha$, convexity of $\ell$ gives
\(
\ell(\bar{\bm r}_{t-1})
+\ip{\bm\theta_t}{\bm z-\bar{\bm r}_{t-1}}
\leq\ell(\bm z)\leq\alpha.
\)
Taking the supremum over $\bm z\in\mathcal L_\alpha$
in the preceding inequality gives
\[
h_{\mathcal L_\alpha}(\bm\theta_t)
\leq
\alpha-\ell(\bar{\bm r}_{t-1})
+\ip{\bm\theta_t}{\bar{\bm r}_{t-1}}.
\]
Together, these bounds give
\[
\alpha-\ell(\bar{\bm r}_{t-1})
\geq
h_{\mathcal L_\alpha}(\bm\theta_t)
-\ip{\bm\theta_t}{\bar{\bm r}_{t-1}}\\
\geq
\ip{\bm\theta_t}{\bm r_t-\bar{\bm r}_{t-1}}.
\]
Now, by this inequaliy, and using
$\bar{\bm r}_t=\bar{\bm r}_{t-1}
+(\bm r_t-\bar{\bm r}_{t-1})/t$,
$L$-smoothness gives
\begin{align*}
\ell(\bar{\bm r}_t)
&\leq \ell(\bar{\bm r}_{t-1})
+\frac1t\ip{\bm\theta_t}
{\bm r_t-\bar{\bm r}_{t-1}}
+\frac{L}{2t^2}
\|\bm r_t-\bar{\bm r}_{t-1}\|^2\leq
\left(1-\frac1t\right)
\ell(\bar{\bm r}_{t-1})
+\frac{\alpha}{t}
+\frac{L\Delta_{\cal R}^2}{2t^2},
\end{align*}
where the final inequality uses
$\|\bm r_t-\bar{\bm r}_{t-1}\|
\leq\Delta_{\cal R}$.
Rearranging, we obtain
\[
t\bigl(\ell(\bar{\bm r}_t)-\alpha\bigr)
\leq
(t-1)\bigl(\ell(\bar{\bm r}_{t-1})-\alpha\bigr)
+\frac{L\Delta_{\cal R}^2}{2t}
\]
Summing from $t=2$ to $T$, the terms telescope, after dividing by $T$, and letting $\alpha\downarrow\alpha^\star$ we get, as required,
\begin{equation*}
\ell(\bar{\bm r}_T)-\alpha^\star
\leq \frac{\ell(\bm r_1)-\alpha^\star}{T}
+\frac{L\Delta_{\cal R}^2}{2T}\sum_{t=2}^T\frac1t.
= O\left(\frac{\log T}{T}\right).
\end{equation*}
(Note $\bm r_1\in\mathcal R$ and $\ell$ is continuous on compact
$\mathcal R$, the initial term $\ell(\bm r_1)-\alpha^\star$ is uniformly
 bounded above.)
\end{proof}

\begin{remark}[Follow-the-Leader interpretation]
The direct-gradient strategy is the Follow-the-Leader (FTL) choice
for the OCO losses in \eqref{eq:unconstrained-ocoloss}: at round $t$, it
minimizes the cumulative losses through round $t-1$. Thus, for $t\ge2$,
\[
\bm\theta_t\in
\arg\min_{\bm\theta\in\Theta_0}
\left\{
\ell^*(\bm\theta)
-\langle\bm\theta,\bar{\bm r}_{t-1}\rangle
\right\}.
\]
Fenchel equality gives the minimizer
$\bm\theta_t=\nabla\ell(\bar{\bm r}_{t-1})$, the steering direction in
\Cref{alg:direct-gradient}. The same interpretation motivates the constrained
algorithms in the next section.
\end{remark}

\section{Online Methods for Constrained OstA}\label{sec:constrained}
We now extend the direct-gradient approach of \Cref{alg:direct-gradient} to
the constrained setting. We incorporate the constraints
by maximizing a regularized Lagrangian over its multipliers. If we
fix the budget for Lagrange multipliers, this gives rates of order
$O(((1+\log T)/T)^{1/3})$ for the objective and constraint violation. We
then combine two multiplier budgets using the multiscale online-learning
method of Bubeck et al.~\cite{bubeck2019multi}; here, we attain almost tight
rates of order $O(\sqrt{(1+\log T)/T})$.

\subsection{Constraint Representation and Assumptions}
\label{ssec:cstr-assumptions}

We define the constraint violation measure and state the assumptions
used below.

For the constrained problem, we represent the feasible
set $\mathcal C$ using $M$ finite convex functions
$g_i:\mathbb R^d\to\mathbb R$. Writing
$\bm g=(g_1,\ldots,g_M)^\top$, define
\[
\mathcal C
=\{\bm z:g_i(\bm z)\leq0,\ i=1,\ldots,M\},
\qquad
\operatorname{viol}(\bm z)
=\|[\bm g(\bm z)]_+\|_2.
\]

\begin{assumption}[Slater's condition]
\label{ass:slater}
For the constrained problem, we assume throughout that there are
$\bm z^\circ\in\mathbb R^d$ and $\sigma>0$ such that
$g_i(\bm z^\circ)\leq-\sigma$ for every $i$.
\end{assumption}

The following lemma relates constraint violation to
distance from the feasible set.

\begin{lemma}[Constraint violation and feasibility]
\label{lem:violation-distance}
For any sequence $(\bm z_T)_T$ in $\mathcal R$,
if $\operatorname{viol}(\bm z_T)\to0$, then
$\dist(\bm z_T,\mathcal C)\to0$.
Furthermore, with
$\kappa:=\sigma^{-1}
\max_{\bm u\in\mathcal R}
\|\bm u-\bm z^\circ\|$,
\[
\dist(\bm z,\mathcal C)
\leq\kappa\operatorname{viol}(\bm z),
\qquad \bm z\in\mathcal R,
\]
\end{lemma}
The proof is standard and is given in the appendix.

For the direct-gradient algorithms, we additionally
assume that $\ell$ and the constraint functions $g_i$
have Lipschitz-continuous gradients on an open
neighbourhood $\mathcal U$ of $\mathcal R$.
Let $L_\ell$ be a Lipschitz constant for
$\nabla\ell$, and choose constants $G,K$ such that
\begin{align}
\|\nabla\bm g(\bm z)\|_{\mathrm{op}}&\leq G,
\qquad
\|\nabla\bm g(\bm z)-\nabla\bm g(\bm z')\|_{\mathrm{op}}
\leq K\|\bm z-\bm z'\|,
\label{ineq:gradient-matrix}
\end{align}
for $\bm z,\bm z'\in\mathcal R$, where
$\|\cdot\|_{\mathrm{op}}$ denotes the Euclidean
operator norm. Finally, let $\Delta_{\mathcal R}$
denote the diameter of $\mathcal R$, and define
the multiplier set
\[
\Lambda_b
=\{\bm\mu\in\mathbb R_+^M:\|\bm\mu\|_2\leq b\},
\qquad b\geq0.
\]

For $t\ge1$, write $\bar\zeta_t:=t^{-1}\sum_{s=1}^t\zeta_s$ for the
average scalar response error through round $t$.

\subsection{Gradient Algorithm with a fixed Budget}
\label{sec:l2dg-fixed}

\paragraph{The regularized objective.}

We obtain the fixed-budget constrained
method by applying the direct-gradient strategy
of \Cref{alg:direct-gradient} to a regularized
objective $H_{b,\gamma}$ instead of $\ell$.
Thus, the steering direction is the gradient of $H_{b,\gamma}$.

For $b\ge0$ and $\gamma>0$, define the smoothed penalty
\begin{equation}
H_{b,\gamma}(\bm z):=\ell(\bm z)+
\max_{\bm\mu\in\Lambda_b}
\left\{\langle\bm\mu,\bm g(\bm z)\rangle
-\frac\gamma2\|\bm\mu\|_2^2\right\}. \label{eq:h-def}
\end{equation}
Note $H_{b,\gamma}(\bm z)\geq\ell(\bm z)$ and  $H_{b,\gamma}(\bm z)=\ell(\bm z)$ on $\mathcal C$.
Also, completing the square above gives
\begin{equation}
\bm\mu_{b,\gamma}(\bm z)=
\frac{b[\bm g(\bm z)]_+}
{\max\{\|[\bm g(\bm z)]_+\|_2,\gamma b\}},\qquad b>0.
\label{eq:l2dg-multiplier}
\end{equation}
For $b=0$, set $\bm\mu_{0,\gamma}=0$. Note that $\bm\mu_{b,\gamma}(\bm z)$ is the Euclidean projection of $\bm g(\bm z)/\gamma$
onto $\Lambda_b$.
The function $H_{b,\gamma}$ is convex. The envelope theorem gives
\begin{equation}
\nabla H_{b,\gamma}(\bm z)
=\nabla\ell(\bm z)+\nabla\bm g(\bm z)\bm\mu_{b,\gamma}(\bm z).
\label{eq:l2dg-gradient}
\end{equation}

\paragraph{Algorithm.}
Algorithm~\ref{alg:l2dg-fixed} implements
this substitution, allowing an arbitrary initial
state and inexact scalar responses.

\begin{algorithm}[H]
\caption{Direct-gradient strategy with a multiplier budget}
\label{alg:l2dg-fixed}
\begin{algorithmic}[1]
\State {\bf Input.} horizon $T$, algorithm parameters: budget $b\ge0$ and smoothness parameter $\gamma>0$.
\State Set (arbitrary) initial state $\bar{\bm r}_0 \in \mathcal R$.
\For{$t=1,\ldots,T$}
\State Compute $\bm\mu_t=\bm\mu_{b,\gamma}(\bar{\bm r}_{t-1})$ by
\eqref{eq:l2dg-multiplier}, and set $\bm\theta_t=\nabla H_{b,\gamma}(\bar{\bm r}_{t-1})$ as per \eqref{eq:l2dg-gradient}. \label{line:gradient}
\State Choose $\bm x_t$ such that
$\max_{\bm y\in\mathcal Y}\langle\bm\theta_t,\bm r(\bm x_t,\bm y)\rangle
\le v(\bm\theta_t)+\zeta_t$, where $\zeta_t\ge0$.
\State Observe $\bm y_t$, set $\bm r_t=\bm r(\bm x_t,\bm y_t)$, and update
$\bar{\bm r}_t=((t-1)\bar{\bm r}_{t-1}+\bm r_t)/t$.
\EndFor
\end{algorithmic}
\end{algorithm}

We note that the parameters $b$ and $\gamma$ are fixed during a run, although they may
depend on $T$.

\paragraph{Analysis.}
We first bound the smoothness of the regularized objective and relate its
penalty to constraint violation. The multiscale analysis uses separate
smoothness bounds for the zero and positive multiplier budgets. The following lemma is proved in the appendix.

\begin{lemma}[Bounds for the regularized objective]
\label{lem:l2dg-regularized-objective}
The gradient of $H_{b,\gamma}$ is Lipschitz
on $\mathcal R$. In particular, we may take
\begin{equation}
\mathsf L_{b,\gamma}
=
\begin{cases}
L_\ell+bK+G^2/\gamma, & b>0,\\
L_\ell, & b=0
\end{cases}
\label{eq:l2dg-smoothness}
\end{equation}
as a Lipschitz constant of $\nabla H_{b,\gamma}$.
For every $\bm z\in\mathcal R$, the regularized objective satisfies
\begin{equation}
\max\left\{\ell(\bm z),\,
\ell(\bm z)+b\operatorname{viol}(\bm z)-\frac{\gamma b^2}{2}\right\}
\le H_{b,\gamma}(\bm z)
\le\ell(\bm z)+b\operatorname{viol}(\bm z).
\label{eq:l2dg-sandwich}
\end{equation}
\end{lemma}

The following smooth averaging inequality is similar to the estimate
in the proof of \Cref{thm:direct-gradient}. We also use it in the multiscale
analysis. The appendix contains the proofs of both lemmas.

\begin{samepage}
\begin{lemma}[Smooth averaging inequality]
\label{lem:smooth-averaging}
Let $H:\mathcal R\to\mathbb R$ be convex and differentiable
with $L_H$-Lipschitz gradient on $\mathcal R$.
For any sequence $\bm r_t\in\mathcal R$ and initial state
$\bar{\bm r}_0\in\mathcal R$, define
\(
\bar{\bm r}_t=\frac{(t-1)\bar{\bm r}_{t-1}+\bm r_t}{t}.
\)
Then, for every $T\ge1$, we have
\begin{equation}
\begin{aligned}
&\sum_{t=1}^T
\Bigl[
\langle\nabla H(\bar{\bm r}_{t-1}),\bar{\bm r}_{t-1}-\bm r_t\rangle
-H(\bar{\bm r}_{t-1})
\Bigr]+TH(\bar{\bm r}_T)\le\frac{L_H\Delta_{\mathcal R}^2}{2}(1+\log T).
\end{aligned}
\label{eq:l2dg-tangent-regret}
\end{equation}
\end{lemma}
\end{samepage}

\paragraph{Main result.}
We now bound the objective excess and constraint violation of
Algorithm~\ref{alg:l2dg-fixed}.

\begin{theorem}[Direct-gradient penalty bound]
\label{thm:l2dg-fixed}
For every $T\ge1$, Algorithm~\ref{alg:l2dg-fixed} satisfies
\begin{equation}
\ell(\bar{\bm r}_T)-\alpha^\star
\le H_{b,\gamma}(\bar{\bm r}_T)-\alpha^\star
\le\frac{\mathsf L_{b,\gamma}\Delta_{\mathcal R}^2(1+\log T)}{2T}+\bar\zeta_T.
\label{eq:l2dg-fixed-objective}
\end{equation}
For $b>0$, the algorithm also satisfies

\begin{equation}
\operatorname{viol}(\bar{\bm r}_T)
\le
\frac{\alpha^\star-\ell_{\min}}{b}+\frac{1}{b}\frac{\mathsf L_{b,\gamma}\Delta_{\mathcal R}^2(1+\log T)}{2T}+ \frac{1}{b}\bar\zeta_T
+\frac{\gamma b}{2}.
\label{eq:l2dg-fixed-violation}
\end{equation}

\end{theorem}

It is then easy to see that the following corollary follows immediately from the above result.
\begin{corollary}\label{cor:l2dg-fast}
    If $\bar \zeta_T = 0$, i.e., when we have exact scalar zero-sum game solvers, setting
\(
b=(\frac{T}{1+\log T})^{1/3}\) and \(
\gamma=(\frac{1+\log T}{T})^{2/3}
\)
gives objective excess and constraint violation bounded above
by $O((\frac{1+\log T}{T})^{1/3})$.
\end{corollary}

\begin{proof}[Proof of \Cref{thm:l2dg-fixed}.]
The minimax guarantee gives a lower bound on the loss in each round
because the penalty vanishes on the approachable sublevel sets. Combining this
lower bound with the smooth averaging inequality in
\Cref{lem:smooth-averaging} bounds the regularized objective at the final
average payoff. The bounds in \Cref{lem:l2dg-regularized-objective} then
give the objective excess and, for $b>0$, the constraint violation.

Write $H=H_{b,\gamma}$. As in the OCO
reduction of \Cref{thm:unconstrained-regret},
replacing $\ell$ by $H$ and evaluating the
dual loss at $\bm\theta=\nabla H(\bm z)$
gives, by Fenchel equality,
\[
f_t(\bm z):=
\langle\nabla H(\bm z),\bm z-\bm r_t\rangle
-H(\bm z).
\]

Now, fix $\alpha>\alpha^\star$. The target $\mathcal L_\alpha$ is approachable,
and $H(\bm z)=\ell(\bm z)\le\alpha$ for every $\bm z\in\mathcal L_\alpha$.
Since $\bm\theta_t=\nabla H(\bar{\bm r}_{t-1})$, convexity gives
\(
H(\bar{\bm r}_{t-1})+
\langle\bm\theta_t,\bm z-\bar{\bm r}_{t-1}\rangle
\le H(\bm z)\le\alpha.
\)
Rearranging and taking the supremum over $\bm z\in\mathcal L_\alpha$, we obtain
\[
    h_{\cal L_\alpha}(\bs\theta_t)
\le\alpha+\langle \bs\theta_t,\bar{\bs r}_{t-1}\rangle-H({\bar {\bs r}}_{t-1}).
\]
Now, let $(r_t)_t$ be the sequence of realized payoffs from \Cref{alg:l2dg-fixed}. The scalar response guarantee and the criterion in \Cref{rem:functional-blackwell}, \eqref{eq:blackwell}, give
\begin{align*}
\langle\bm\theta_t,\bm r_t\rangle
\le v(\bm\theta_t)+\zeta_t
\le h_{\mathcal L_\alpha}(\bm\theta_t)+\zeta_t
\le\alpha+\langle\bm\theta_t,\bar{\bm r}_{t-1}\rangle
-H(\bar{\bm r}_{t-1})+\zeta_t.
\end{align*}
By the definition of $f_t$, we obtain
$f_t(\bar{\bm r}_{t-1})\ge-\alpha-\zeta_t$.
To simplify the notation, let
$E_T:=\mathsf L_{b,\gamma}\Delta_{\mathcal R}^2(1+\log T)/(2T)$.
In \Cref{lem:smooth-averaging}, take $H=H_{b,\gamma}$ and
$L_H=\mathsf L_{b,\gamma}$. The bracketed term is then
$f_t(\bar{\bm r}_{t-1})$. Combining with the lower bound on $f_t$ gives
\[
-T\alpha-\sum_{t=1}^T\zeta_t
\le
\sum_{t=1}^T f_t(\bar{\bm r}_{t-1})
\le TE_T-TH(\bar{\bm r}_T).
\]
This implies $H(\bar{\bm r}_T) \le \alpha + E_T + \bar \zeta_T$.
Letting $\alpha\downarrow\alpha^\star$ gives
$H(\bar{\bm r}_T)\le\alpha^\star+E_T+\bar\zeta_T$.
Since $\ell\le H$, we have
\[
\ell(\bar{\bm r}_T) - \alpha^\star \leq E_T + \bar\zeta_T
\]
which proves \eqref{eq:l2dg-fixed-objective} as required.
For the constraint violation, the lower bound in \eqref{eq:l2dg-sandwich} gives
\begin{align*}
b\operatorname{viol}(\bar{\bm r}_T)
\le H(\bar{\bm r}_T)-\ell(\bar{\bm r}_T)+\frac{\gamma b^2}{2}\le\alpha^\star-\ell_{\min}+E_T+\bar\zeta_T+\frac{\gamma b^2}{2}.
\end{align*}
Dividing by $b$ gives \eqref{eq:l2dg-fixed-violation} and completes the proof.
\end{proof}

\subsection{Multiscale Direct-Gradient Algorithm}
\label{sec:l2dg-multiscale}

The fixed-budget method of \Cref{sec:l2dg-fixed}
involves a trade-off between objective excess
and constraint violation. To optimally address this, we
combine two instances of the direct-gradient strategy
in \Cref{alg:l2dg-fixed}, each with a different
multiplier budget. Both use the same running average
payoff to compute their steering directions: the
first does not penalize constraint violations,
while the second imposes a larger penalty to
improve feasibility. Drawing on the multiscale
online-learning framework of \cite{bubeck2019multi},
a master algorithm adaptively combines these
directions to select a single scalar response
at each round. With sufficiently accurate scalar
responses, this yields convergence rates of order
$O(\sqrt{(1+\log T)/T})$ for objective excess
and constraint violation. The next subsection shows that this bound is near optimal.
Throughout this subsection, we
assume without loss of generality that
$\ell\ge0$ on $\mathcal R$, by replacing
$\ell$ with $\ell-\min_{\bm z\in\mathcal R}
\ell(\bm z)$.

\paragraph{Parameter choices.}
For a fixed horizon $T\ge2$, we use the following parameter choices
throughout this subsection:
\begin{subequations}\label{eq:l2dg-ms-parameters}
\begin{align}
b_0&=0,\qquad b_1=\sqrt T,\qquad
\gamma=\frac{\sqrt{1+\log T}}{T},
\qquad
\eta=\frac14\sqrt{\frac{1+\log T}{T}},
\label{eq:l2dg-ms-rates}\\
C&:=1+\max_{\bm z\in\mathcal R}
\Bigl\{
|\ell(\bm z)|+\|\bm g(\bm z)\|_2
+\Delta_{\mathcal R}\|\nabla\ell(\bm z)\|_2
+G\Delta_{\mathcal R}
\Bigr\},\\
c_0&=C,\qquad c_1=C(1+\sqrt T),\qquad \sum_{t=1}^T \zeta_t \leq 1 + \log T.
\label{eq:l2dg-ms-scales}
\end{align}
\end{subequations}
Note that $C$ is finite because $\ell$, $\bm g$, and $\nabla\ell$
are continuous and $\mathcal R$ is compact.
\paragraph{The multiscale construction.}
We now describe the updates in Algorithm~\ref{alg:l2dg-multiscale}.
Given $H_{b,\gamma}$ in \eqref{eq:h-def}, we write
$H_j=H_{b_j,\gamma}$ for $j\in\{0,1\}$ and define
the loss function for expert $j$ at round $t$ by
\begin{align}
f_{t,j}(\bs z)
:= \langle \nabla H_j(\bs z) , \bs z - \bs r_t  \rangle - H_j(\bs z)
\label{eq:l2dg-ms-feedback}
\end{align}

A master algorithm combines the two experts according to weights
$\bm p_t=(p_{t,0},p_{t,1})$, by taking:
\[
\begin{aligned}
\widehat{\bm\theta}_t
&=p_{t,0}\nabla H_{b_0,\gamma}(\bar{\bm r}_{t-1})
+p_{t,1}\nabla H_{b_1,\gamma}(\bar{\bm r}_{t-1})\\
&=\nabla\ell(\bar{\bm r}_{t-1})
+\nabla\bm g(\bar{\bm r}_{t-1})
\bigl(p_{t,0}\bm\mu_{b_0,\gamma}(\bar{\bm r}_{t-1})
+p_{t,1}\bm\mu_{b_1,\gamma}(\bar{\bm r}_{t-1})\bigr).
\end{aligned}
\]
where we recall $\bm \mu_{b,\gamma}$ from \eqref{eq:l2dg-multiplier}.
The loss scales in \eqref{eq:l2dg-ms-scales} are chosen so that
$|f_{t,j}(\bar{\bm r}_{t-1})|\le c_j$, as verified at the start of the proof
of \Cref{thm:l2dg-multiscale}.
The master algorithm starts from $\bs p_1 = (c_1, c_0) / (c_0 + c_1)$, and updates its weights using the observed loss sequences by letting
\begin{equation}
p_{t+1,j}=p_{t,j}
\exp\left(-\eta \cdot \frac{f_{t,j}(\bar{\bs r}_{t-1})}{c_j}
-\frac{\rho_t}{c_j}\right),\qquad j=0,1,
\label{eq:l2dg-ms-update}
\end{equation}
where $\rho_t\in\mathbb R$ is chosen so that the updated weights sum to one, and $\eta \in (0,1/4)$ is a learning rate parameter.

\begin{algorithm}
\caption{Multiscale direct-gradient strategy}
\label{alg:l2dg-multiscale}
\begin{algorithmic}[1]
\State \textbf{Input.} horizon $T$, budgets $b_0,b_1$, smoothness parameter $\gamma$, and  learning rate $\eta$; loss bounds $c_0,c_1$.
\State Set initial state $\bar{\bm r}_0 \in \cal R$ and $\bm p_1=(c_1,c_0)/(c_0+c_1)$.
\For{$t=1,\ldots,T$}
\State For $j=0,1$, compute $\bm\mu_t^{(j)} := \bm\mu_{b_j,\gamma}(\bar{\bm r}_{t-1})$ and $\bm\theta_t^{(j)} := \nabla H_j(\bar{\bm r}_{t-1})$ using \eqref{eq:l2dg-multiplier}-\eqref{eq:l2dg-gradient}.
\State Set $\widehat{\bm\theta}_t=p_{t,0}\bm\theta_t^{(0)}+p_{t,1}\bm\theta_t^{(1)}$.
\State Choose $\bm x_t$ such that $\max_{\bm y\in\mathcal Y}\langle\widehat{\bm\theta}_t,\bm r(\bm x_t,\bm y)\rangle\le v(\widehat{\bm\theta}_t)+\zeta_t$.\label{line:multi-best-response}
\State Observe $\bm r_t=\bm r(\bm x_t,\bm y_t)$.
\State Compute $f_{t,j}$, $j=0,1$, using \eqref{eq:l2dg-ms-feedback}.
\State Update $\bm p_{t+1}$ using \eqref{eq:l2dg-ms-update}, choosing $\rho_t$ to normalize the weights.
\State Set $\bar{\bm r}_t=((t-1)\bar{\bm r}_{t-1}+\bm r_t)/t$.
\EndFor
\end{algorithmic}
\end{algorithm}

Define the master loss $\widehat f_t$ and the cumulative regret $\Reg_{T,j}$ against expert $j$ by
\begin{align}
\widehat f_t
:=\sum_{i=0}^1 p_{t,i}
f_{t,i}(\bar{\bm r}_{t-1}),
\qquad
\Reg_{T,j}
:=\sum_{t=1}^T
\left(\widehat f_t
-f_{t,j}(\bar{\bm r}_{t-1})\right). \label{eq:fhat-def}
\end{align}
The proof of the following lemma rederives the regret estimate of
\textcite[Proposition~10]{bubeck2019multi} for two experts and uses the lower
bound on the master loss to control the weighted second moments.

\begin{lemma}[Proposition 10 \cite{bubeck2019multi}]
\label{lem:l2dg-ms-master-regret}
Fix $T\ge2$ and take $\eta,c_0,c_1$ as in
\eqref{eq:l2dg-ms-parameters}. Consider the master update
\eqref{eq:l2dg-ms-update} with initial weights
$\bm p_1=(p_{1,0},p_{1,1})=(c_1,c_0)/(c_0+c_1)$.
Suppose $|f_{t,j}(\bar{\bm r}_{t-1})|\le c_j$ for $j=0,1$ and
$1\le t\le T$. Suppose also that $\widehat f_t\ge-\alpha-\zeta_t$
for $1\le t\le T$, where $\alpha\ge0$, $\zeta_t\ge0$, and
$\sum_{t=1}^T\zeta_t\le1+\log T$. Then, for $j=0,1$,
\[
\Reg_{T,j}\le20(c_j+\alpha+1)\sqrt{T(1+\log T)}.
\]
\end{lemma}

For completeness, we provide a proof of the proposition in the appendix.

\begin{theorem}[Multiscale gradient bound]
\label{thm:l2dg-multiscale}

For Algorithm~\ref{alg:l2dg-multiscale}
with parameters \eqref{eq:l2dg-ms-parameters} and any strategy of Player~2,
we have
\[
\ell(\bar{\bm r}_T)-\alpha^\star
\le O\!\left(\sqrt{\frac{\log T}{T}}\right)
\qquad
\text{and} \qquad
\operatorname{viol}(\bar{\bm r}_T)
\le O\!\left(\sqrt{\frac{\log T}{T}}\right).
\]

\end{theorem}

\begin{proof}
We bound the expert losses and use the minimax guarantee to bound
the master loss from below. This lets us apply
\Cref{lem:l2dg-ms-master-regret} to transfer the lower bound on cumulative
master loss to each expert, up to its regret term. Applying
\Cref{lem:smooth-averaging} to each expert then bounds its regularized
objective at the final average payoff. The zero-budget expert gives the
objective excess bound, and the positive-budget expert gives the constraint
violation bound through \Cref{lem:l2dg-regularized-objective}.

Fix $j\in\{0,1\}$ and
$\bm z\in\mathcal R$, and write
$\bm\mu_j=\bm\mu_{b_j,\gamma}(\bm z)$.
Using \eqref{eq:l2dg-gradient},
\eqref{eq:l2dg-ms-feedback}, and the
bounds in \Cref{ssec:cstr-assumptions} on the gradients, multipliers
and payoff diameter, in particular
$\|\bm\mu_j\|_2\le b_j$ and
$\|\bm z-\bm r_t\|_2\le\Delta_{\mathcal R}$:
\[
\begin{aligned}
|f_{t,j}(\bm z)| &=\Bigl|\langle\nabla\ell(\bm z),\bm z-\bm r_t\rangle
-\ell(\bm z) +\left\langle\bm\mu_j,
\nabla\bm g(\bm z)^\top(\bm z-\bm r_t)
-\bm g(\bm z)\right\rangle
+\tfrac{\gamma}{2}\|\bm\mu_j\|_2^2\Bigr|\\
&\le |\ell(\bm z)|
+\Delta_{\mathcal R}\|\nabla\ell(\bm z)\|_2
+b_j\bigl(\|\bm g(\bm z)\|_2
+G\Delta_{\mathcal R}\bigr)
+\tfrac{\gamma b_j^2}{2}\\
&\le (C-1)(1+b_j)
+\tfrac{\gamma b_j^2}{2}
\le C(1+b_j)=c_j,
\end{aligned}
\]
where the last two inequalities use the
definition of $C$ and $\gamma b_j\le1$,
respectively.

Fix $\alpha>\alpha^\star$. Consider some time $t$ and set
$\bm\theta_t^{(j)}=\nabla H_j(\bar{\bm r}_{t-1})$. For every
$\bm z'\in\mathcal L_\alpha$, convexity of $H_j$ gives
\[
H_j(\bar{\bm r}_{t-1})+\langle\bm\theta_t^{(j)},\bm z'-\bar{\bm r}_{t-1}\rangle
\le H_j(\bm z')=\ell(\bm z')\le\alpha \quad \text{implying} \quad
\langle \bs\theta_t^{(j)},\bs z'\rangle
\le\alpha+ \langle \bs\theta_t^{(j)},\bar{\bm r}_{t-1}\rangle-H_j(\bar{\bm r}_{t-1}) \ .
\]
Multiplying by $p_{t,j}$, summing over $j$, and taking the supremum
over $\bm z'\in\mathcal L_\alpha$ gives
$h_{\mathcal L_\alpha}(\widehat{\bm\theta}_t)
\le \alpha+\langle\widehat{\bm\theta}_t,\bar{\bm r}_{t-1}\rangle
-\sum_j p_{t,j}H_j(\bar{\bm r}_{t-1})$.
The criterion in \Cref{rem:functional-blackwell}, \eqref{eq:blackwell}, and
the scalar response in Line~\ref{line:multi-best-response} of
Algorithm~\ref{alg:l2dg-multiscale} then give
\begin{align}
\langle\widehat{\bm\theta}_t,\bm r_t\rangle
\le v(\widehat{\bm\theta}_t)+\zeta_t
\le h_{\mathcal L_\alpha}(\widehat{\bm\theta}_t)+\zeta_t \le\alpha + \langle \widehat{\bm\theta}_t, \bar{\bm r}_{t-1} \rangle - \sum_j p_{t,j} H_j (\bar{\bm r}_{t-1}) +\zeta_t. \label{ineq:multi-main}
\end{align}
By the definition of $\widehat f_t$ and \eqref{eq:l2dg-ms-feedback},
$\widehat f_t=\sum_j p_{t,j}(\langle\bm\theta_t^{(j)},
\bar{\bm r}_{t-1}-\bm r_t\rangle-H_j(\bar{\bm r}_{t-1}))$.
Thus, rearranging \eqref{ineq:multi-main}  (recalling the definition of $\widehat{\bm \theta}_t$ and letting $\alpha\downarrow\alpha^\star$) gives
\begin{align} \widehat f_t\ge-\alpha^\star-\zeta_t  \ . \label{ineq:m_lb}\end{align}

The bounds $|f_{t,j}(\bar{\bm r}_{t-1})|\le c_j$ for $j=0,1$
and all $t\le T$, proved at the start of this proof, and the lower bound
on $\widehat f_t$ in \eqref{ineq:m_lb} verify the loss hypotheses of
\Cref{lem:l2dg-ms-master-regret} with the lemma parameter set to
$\alpha^\star\ge0$.
The error bound $\sum_{t=1}^T\zeta_t\le1+\log T$ from \eqref{eq:l2dg-ms-scales} also meets the lemma's
hypothesis. Consequently, we infer
\[
\Reg_{T,j}\le20(c_j+\alpha^\star+1)\sqrt{T(1+\log T)},
\qquad j=0,1.
\]

We now apply \Cref{lem:smooth-averaging} to each expert function
$H_j=H_{b_j,\gamma}$. By \eqref{eq:l2dg-smoothness}, its gradient is
Lipschitz with constant $\mathsf L_{b_j,\gamma}$. Using
\eqref{eq:l2dg-ms-feedback}, we obtain
\begin{equation}
\sum_{t=1}^T f_{t,j}(\bar{\bm r}_{t-1})+T H_j(\bar{\bm r}_T)
\le\frac{\mathsf L_{b_j,\gamma}\Delta_{\mathcal R}^2(1+\log T)}{2},
\qquad j=0,1.
\label{ineq:reuse-regret}
\end{equation}
By the definition of master regret and \eqref{ineq:m_lb}, the sum
on the left is $\sum_{t=1}^T\widehat f_t-\Reg_{T,j}$, which is at least
$-T\alpha^\star-\sum_{t=1}^T\zeta_t-\Reg_{T,j}$.
We use the zero budget ($j=0$) to bound objective excess and the
positive budget ($j=1$) to bound constraint violation.
Taking $j=0$ in \eqref{ineq:reuse-regret}, using $H_0=\ell$ and
$\mathsf L_{0,\gamma}=L_\ell$, and dividing by $T$ gives
\begin{align}
    -\alpha^* - \frac{\Reg_{T,0}}{T} - \bar{\zeta}_T + \ell(\bar{\bs r}_T) \le \frac{L_\ell\Delta_{\mathcal R}^2(1+\log T)}{2T} \ .\label{ineq:excess-ub}
\end{align}

Taking $j=1$ in \eqref{ineq:reuse-regret} and using $H_1(\bs z) \ge \ell(\bs z) + b_1 \text{viol}(\bs z)- \gamma b_1^2/2$ and $\ell(\bs z) \ge \ell_{\min}$ gives
\begin{align}
    \ell_{\min} -\alpha^* - \frac{\Reg_{T,1}}{T} - \bar{\zeta}_T + b_1 \text{viol}(\bar{\bs r}_T)- \gamma b_1^2/2 \le \frac{{\sf L}_{\sqrt{T}, \gamma}\Delta_{\mathcal R}^2(1+\log T)}{2T} \ .\label{ineq:violation-ub}
\end{align}
Substituting the parameter choices from \eqref{eq:l2dg-ms-parameters} into
\eqref{ineq:excess-ub} and \eqref{ineq:violation-ub} and applying
Lemma \ref{lem:l2dg-ms-master-regret} gives
\begin{align*}
    \ell(\bar{\bs r}_T) -\alpha^*
    &\le \frac{L_\ell\Delta_{\mathcal R}^2(1+\log T)}{2T}
        + \frac{\Reg_{T,0}}{T} + \bar{\zeta}_T
    \le O\!\left(\sqrt{\frac{\log T}{T}}\right), \\
    \text{viol}(\bar{\bs r}_T)
    &\le \frac{{\sf L}_{\sqrt{T}, \gamma}\Delta_{\mathcal R}^2(1+\log T)}{2T\sqrt{T}}
        + \frac{\alpha^* - \ell_{\min}}{\sqrt{T}}
        + \frac{\Reg_{T,1}}{T\sqrt{T}}
        + \frac{\bar{\zeta}_T}{\sqrt{T}} + \frac{\gamma \sqrt{T}}2
      \le O\!\left(\sqrt{\frac{\log T}{T}}\right) \ ,
\end{align*}
where we used ${\sf L}_{\sqrt{T}, \gamma} = L_\ell + \sqrt{T} K + \frac{G^2 T}{\sqrt{1+\log T}}$ from \eqref{eq:l2dg-smoothness}, which gives the required bound.
\end{proof}

\section{Lower bound on performance guarantees}\label{sec:lower-bound}
By definition, no algorithm can approach a sublevel set $\mathcal L_\alpha$
with $\alpha<\alpha^\star$. We now ask how fast an algorithm can
approach the optimal level $\alpha^\star$.
We give separate lower bounds of order $T^{-1/2}$ on expected objective
excess for a general convex unconstrained game and on expected constraint
violation for a smooth constrained game. The violation lower bound matches the exponent in the upper rate of \Cref{thm:l2dg-multiscale}, leaving a factor of order $\sqrt{\log T}$ between the bounds.
\begin{proposition}\label{prop:hard-instance} There exist an instance of unconstrained OstA and a
randomized strategy of player~2 such that every strategy of player~1
satisfies, for every $T\ge1$,
\[
\mathbb E\big[\ell(\bar{\bm r}_T)\big]\ \ge\ \alpha^\star+\frac{1}{2\sqrt{3T}} \ .
\]
Moreover, there exist an instance of constrained OstA satisfying the
assumptions of \Cref{sec:constrained} and a randomized strategy of player~2
such that every strategy of player~1 satisfies, for every $T\ge1$,
\[
\ex{\operatorname{viol}(\bar{\bs r}_T)} \ge \mathbb E\big[\dist(\bar{\bm r}_T,\mathcal C)\big]\ \ge\ \frac{1}{2\sqrt{3T}} \ .
\]
\end{proposition}

For general convex unconstrained losses,
\Cref{thm:unconstrained-regret} can match the order of the objective lower
bound above.
Smoothness can permit faster convergence in the unconstrained case, as
\Cref{thm:direct-gradient} shows. For smooth constrained games, worst-case
expected constraint violation is $\Omega(T^{-1/2})$.
The upper bound in \Cref{thm:l2dg-multiscale} matches this order
up to a factor of order $\sqrt{\log T}$.

{\it Proof of \Cref{prop:hard-instance}.}
Consider the following unconstrained OstA instance
\[
\mathcal X=[0,1],\qquad
\mathcal Y=[-1,1],\qquad
\bm r(x,y)=((x-1)y,xy), \qquad \ell(\bm z)=\max\{0,z_1,z_2\}\,.
\]
For each fixed $y\ge0$ take $x=0$, and for $y<0$ take $x=1$.
The respective payoffs $(-y,0)$ and $(0,y)$ lie in the negative orthant
$\{\bm z\in\mathbb R^2:z_1\le0,\ z_2\le0\}$.
Every halfspace containing the orthant therefore satisfies
\eqref{eq:blackwell-halfspace}. The orthant, which is precisely
$\mathcal L_0$, is approachable. Since $\ell\ge0$, this gives $\alpha^\star=0$.

Suppose the opponent plays independent symmetric
Rademacher variables $y_t \in \{-1, +1\}$, independently of the
player's current action. For any nonanticipating strategy of
player 1, define
\[
A_T=\sum_{t=1}^T x_ty_t \ ,\qquad
S_T=\sum_{t=1}^T y_t \ .
\]
Consequently, we have $T\bar{\bm r}_T=(A_T-S_T,A_T)$, and
\[
T\ell(\bar{\bm r}_T)
=\max\{0,A_T-S_T,A_T\}
\ge \max\{A_T-S_T,A_T\}
= A_T+(-S_T)_+.
\]
Since $\mathbb E[A_T]=0$ and $S_T$ is symmetric, we have the required
inequality
\begin{align}
\mathbb E[\ell(\bar{\bm r}_T)]
&\ge
\frac{\mathbb E[(-S_T)_+]}{T}
=\frac{\mathbb E|S_T|}{2T}
\ge
\frac{(\mathbb E[S_T^2])^{3/2}}
{2T\sqrt{\mathbb E[S_T^4]}}
\ge\frac{1}{2\sqrt{3T}}.
\label{ineq:ell-lb}
\end{align}
The middle inequality in \eqref{ineq:ell-lb} follows from Hölder's
inequality.
The final inequality follows since $\mathbb E[S_T^2]=T$ and the
independent symmetric Rademacher variables give
\[
\mathbb E[S_T^4]
=\sum_{t=1}^T\mathbb E[y_t^4]
+6\sum_{1\le s<t\le T}
\mathbb E[y_s^2y_t^2]
=3T^2-2T
\le3T^2.
\]

We now move to the constrained OstA problem. Consider the same game but with $\ell \equiv 0$. The constraint functions are $g_1(\bs z) = z_1$ and $g_2(\bs z) = z_2$, i.e., $\cal C = \bb R_-^2$. The preceding halfspace argument proves that this feasible set is approachable. Notice that both the loss and constraint functions are smooth and satisfy the assumptions in \Cref{sec:constrained}. Moreover, we have $\text{viol}(\bs z) \ge \max \{0, z_1, z_2\}$ where the right-hand side is the loss function for the unconstrained instance. Thus, the bound in \eqref{ineq:ell-lb} implies that
$\mathbb E[\operatorname{viol}(\bar{\bm r}_T)]
\ge\expar{|S_T|}/(2T)=\Omega(T^{-1/2})$. Since
$\dist(\bm z,\mathcal C)=\|[\bm z]_+\|_2=\operatorname{viol}(\bm z)$,
the same lower bound holds for expected
distance to the feasible set $\cal C$. Thus no algorithm can guarantee a
uniformly faster expected constraint-violation rate
over the smooth constrained problem class. The proof is now complete.  \hfill \qedsymbol

\appendix
\stepcounter{section}
\section*{Appendix. Additional Proofs}
\addcontentsline{toc}{section}{Appendix. Additional Proofs}
\begin{proof}[Proof of \Cref{lem:violation-distance}.]
For the first assertion, suppose that a subsequence
remains a positive distance from $\mathcal C$.
By compactness of $\mathcal R$, it has a convergent
subsequence whose limit belongs to $\mathcal C$
by continuity of the constraints, a contradiction.

For the second, fix $\bm z\in\mathcal R$, set
$v=\max_i[g_i(\bm z)]_+$ and
$\lambda=v/(v+\sigma)$, and let
$\bm z'=(1-\lambda)\bm z+\lambda\bm z^\circ$.
By convexity,
\(
g_i(\bm z')
\leq(1-\lambda)v-\lambda\sigma=0,
\)
so $\bm z'\in\mathcal C$. Consequently,
\[
\dist(\bm z,\mathcal C)
\leq\|\bm z-\bm z'\|
=\lambda\|\bm z-\bm z^\circ\|
\leq\kappa v
\leq\kappa\operatorname{viol}(\bm z).
\]
\end{proof}

\begin{proof}[Proof of \Cref{lem:l2dg-regularized-objective}.]\label{prf:l2dg-regularized-objective}
The nonexpansiveness of Euclidean
projection and \eqref{ineq:gradient-matrix} give
$\|\bm\mu_{b,\gamma}(\bm z)
-\bm\mu_{b,\gamma}(\bm z')\|_2
\le (G/\gamma)\|\bm z-\bm z'\|_2$.
Together with
$\|\bm\mu_{b,\gamma}(\bm z)\|_2\le b$
and \eqref{eq:l2dg-gradient}, this gives
the stated bound for $b>0$. When $b=0$,
we have $H_{0,\gamma}=\ell$.

For the upper bound, dropping the nonpositive regularization term shows that the maximized penalty is at most the unregularized maximum,
$b\|[\bm g(\bm z)]_+\|_2$. For the lower bound, evaluating at $\bm\mu=0$
gives $H_{b,\gamma}\ge\ell$. The other term follows by choosing
$\bm\mu=b[\bm g(\bm z)]_+/\|[\bm g(\bm z)]_+\|_2$
(when $[\bm g(\bm z)]_+=0$, take $\bm\mu=0$).
\end{proof}

\begin{proof}[Proof of \Cref{lem:smooth-averaging}.]
Define $D_H(\bm x,\bm y):=H(\bm x)-H(\bm y)
-\langle\nabla H(\bm y),\bm x-\bm y\rangle$, the Bregman divergence with respect to $H$.
For $\bm x,\bm y\in\mathcal R$, let $\bm d=\bm x-\bm y$. The segment
from $\bm y$ to $\bm x$ lies in $\mathcal R$ by convexity. Integrating
along it and using Cauchy--Schwarz and the Lipschitz gradient bound gives
\begin{equation}
D_H(\bm x,\bm y)
=\int_0^1\langle\nabla H(\bm y+s\bm d)-\nabla H(\bm y),\bm d\rangle\,ds
\le\int_0^1 L_Hs\|\bm d\|_2^2\,ds
=\frac{L_H}{2}\|\bm x-\bm y\|_2^2.
\label{ineq:d-ub}
\end{equation}
The averaging recursion keeps each $\bar{\bm r}_t$ in $\mathcal R$
and gives $t(\bar{\bm r}_t-\bar{\bm r}_{t-1})=\bm r_t-\bar{\bm r}_{t-1}$.
Substituting this identity into the divergence gives
\[
tD_H(\bar{\bm r}_t,\bar{\bm r}_{t-1})
=\langle\nabla H(\bar{\bm r}_{t-1}),\bar{\bm r}_{t-1}-\bm r_t\rangle
-H(\bar{\bm r}_{t-1})+tH(\bar{\bm r}_t)-(t-1)H(\bar{\bm r}_{t-1}).
\]
Summing over $t$ telescopes the last two terms, so the left-hand side
of \eqref{eq:l2dg-tangent-regret} equals
$\sum_{t=1}^T tD_H(\bar{\bm r}_t,\bar{\bm r}_{t-1})$.
Since $\|\bar{\bm r}_t-\bar{\bm r}_{t-1}\|_2\le\Delta_{\mathcal R}/t$,
\eqref{ineq:d-ub} bounds each summand by $L_H\Delta_{\mathcal R}^2/(2t)$.
Now $\sum_{t=1}^T 1/t\le1+\log T$ gives the result.
\end{proof}

\begin{proof}[Proof of \Cref{lem:l2dg-ms-master-regret}.]
Define $V_t:=\sum_i p_{t,i}f_{t,i}^2(\bar{\bm r}_{t-1})/c_i$. Since $\eta\le1/4$
and $|f_{t,i}(\bar{\bm r}_{t-1})|\le c_i$, the inequality $e^x\le1+x+x^2$ for $|x|\le1$ gives
\[
\sum_i c_i p_{t,i}\exp(-\eta f_{t,i}(\bar{\bm r}_{t-1})/c_i)
\le \sum_i c_i p_{t,i}-\eta\widehat f_t+\eta^2 V_t.
\]
Conversely, the update \eqref{eq:l2dg-ms-update} and $e^x\ge1+x$ give
\[
\sum_i c_i p_{t,i}\exp(-\eta f_{t,i}(\bar{\bm r}_{t-1})/c_i)
=\sum_i c_i p_{t+1,i}\exp(\rho_t/c_i)
\ge\rho_t+\sum_i c_i p_{t+1,i},
\]
where we used $\sum_i p_{t+1,i}=1$. Combining these inequalities gives
\[
\eta\widehat f_t\le
\sum_i c_i(p_{t,i}-p_{t+1,i})+\eta^2 V_t-\rho_t.
\]
The update \eqref{eq:l2dg-ms-update} gives
$c_j\log(\frac{p_{t+1,j}}{p_{t,j}})=-\eta f_{t,j}(\bar{\bm r}_{t-1})-\rho_t$.
Subtracting $\eta f_{t,j}(\bar{\bm r}_{t-1})$ from both sides above,
\[
\eta(\widehat f_t-f_{t,j}(\bar{\bm r}_{t-1}))
\le c_j\log\frac{p_{t+1,j}}{p_{t,j}}
+\sum_i c_i(p_{t,i}-p_{t+1,i})+\eta^2 V_t.
\]
Summing over $t$ and using $0<p_{T+1,j}\le1$ gives
\begin{equation}
\Reg_{T,j}\le\frac{K_j}{\eta}+\eta\sum_{t=1}^T V_t,
\qquad \text{where} \quad K_j:=c_j\log\frac1{p_{1,j}}+\sum_i c_i p_{1,i}.
\label{ineq:M-reg-def}
\end{equation}
The initialization and $c_0\le c_1$ give
$p_{1,j}\ge c_0/(2c_1)$ and
$c_0p_{1,0}+c_1p_{1,1}=2c_0c_1/(c_0+c_1)\le 2c_j$.
Thus $K_j\le c_j[\log(2c_1/c_0)+2]$.

The assumed lower bound $\widehat f_t\ge-\alpha-\zeta_t$ gives
$|\widehat f_t|\le\widehat f_t+2\alpha+2\zeta_t$.
Using $|f_{t,i}(\bar{\bm r}_{t-1})|\le c_i$ and
$p_{t,1}|f_{t,1}(\bar{\bm r}_{t-1})|=|\widehat f_t-p_{t,0}f_{t,0}(\bar{\bm r}_{t-1})|$, we obtain
\[
V_t \le p_{t,0}|f_{t,0}(\bar{\bm r}_{t-1})|+p_{t,1}|f_{t,1}(\bar{\bm r}_{t-1})|
\le
2p_{t,0}|f_{t,0}(\bar{\bm r}_{t-1})|  + |\widehat f_t|
\le 2c_0+|\widehat f_t|
\le \widehat f_t+2c_0+2\alpha+2\zeta_t.
\]
Summing over $t$ and using
$\sum_{t=1}^T\widehat f_t=\Reg_{T,j}+\sum_{t=1}^T f_{t,j}(\bar{\bm r}_{t-1})
\le\Reg_{T,j}+Tc_j$ from \eqref{eq:fhat-def}, we infer
\[
\sum_{t=1}^T V_t\le\Reg_{T,j}
+T(c_j+2c_0+2\alpha)+2\sum_{t=1}^T\zeta_t.
\]
Moreover, by \eqref{ineq:M-reg-def},
\begin{equation*}
(1-\eta)\Reg_{T,j}\le\frac{K_j}{\eta}
+\eta T(c_j+2c_0+2\alpha)+2\eta\sum_{t=1}^T\zeta_t.
\end{equation*}
Since $c_1/c_0=1+\sqrt T$, we have
$\log(2c_1/c_0)+2\le3(1+\log T)$. Applying the bound on $K_j$,
$(1-\eta)^{-1}\le4/3$, and $\sum_t\zeta_t\le1+\log T$ gives
\begin{align*}
\Reg_{T,j}
&\le\frac43\left(\frac{3c_j(1+\log T)}{\eta}
+\eta T(c_j+2c_0+2\alpha)+2\eta(1+\log T)\right) \notag\\
&\le\frac43\left(12c_j+\frac14(c_j+2c_0+2\alpha)
+\frac12\frac{1+\log T}{T}\right)\sqrt{T(1+\log T)} \notag\\
&\le20(c_j+\alpha+1)\sqrt{T(1+\log T)},\qquad j=0,1.
\end{align*}
The last step uses $c_0\le c_j$ and $1+\log T\le T$. The proof is now complete.
\end{proof}

\printbibliography[title={References}]

@inproceedings{Blackwell1954,
  author    = {Blackwell, David},
  title     = {Controlled Random Walks},
  booktitle = {Proceedings of the International Congress of Mathematicians, Amsterdam, 1954},
  volume    = {3},
  pages     = {336--338},
  year      = {1954}
}

@article{grandclement2024,
  author  = {Grand-Cl{\'e}ment, Julien and Kroer, Christian},
  title   = {Solving Optimization Problems with
             {Blackwell} Approachability},
  journal = {Mathematics of Operations Research},
  volume  = {49},
  number  = {2},
  pages   = {697--728},
  year    = {2024},
  doi     = {10.1287/moor.2023.1376}
}

@article{devanur,
  author  = {Agrawal, Shipra and Devanur, Nikhil R.},
  title   = {Bandits with Global Convex Constraints and Objective},
  journal = {Operations Research},
  volume  = {67},
  number  = {5},
  pages   = {1486--1502},
  year    = {2019},
  doi     = {10.1287/opre.2019.1840}
}

@article{manshadi2023fair,
  title={Fair dynamic rationing},
  author={Manshadi, Vahideh and Niazadeh, Rad and Rodilitz, Scott},
  journal={Management Science},
  volume={69},
  number={11},
  pages={6818--6836},
  year={2023},
  doi={10.1287/mnsc.2023.4700}
}

@article{lodi2024fairness,
  title={Fairness over time in dynamic resource allocation with an application in healthcare},
  author={Lodi, Andrea and Olivier, Philippe and Pesant, Gilles and Sankaranarayanan, Sriram},
  journal={Mathematical Programming},
  volume={203},
  number={1--2},
  pages={285--318},
  year={2024},
  doi={10.1007/s10107-022-01904-6}
}

@unpublished{lee2025offer,
  title={Who to Offer, and When: Redesigning Feeding America's Real-Time Donation Tool},
  author={Lee, Soonbong and Manshadi, Vahideh and Saban, Daniela},
  year={2025},
  note={Working paper},
  doi={10.2139/ssrn.5592190}
}

@article{chen2026utility,
  title={Utility fairness in contextual dynamic pricing with demand learning},
  author={Chen, Xi and Simchi-Levi, David and Wang, Yining},
  journal={Management Science},
  volume={72},
  number={3},
  pages={2619--2633},
  year={2026},
  doi={10.1287/mnsc.2023.03956}
}

@article{Blackwell1956,
  author  = {Blackwell, David},
  title   = {An Analog of the Minimax Theorem for Vector Payoffs},
  journal = {Pacific Journal of Mathematics},
  volume  = {6},
  number  = {1},
  pages   = {1--8},
  year    = {1956},
  doi     = {10.2140/pjm.1956.6.1}
}

@article{balseiro2021regularized,
  title={Regularized Online Allocation Problems: Fairness and Beyond},
  author={Balseiro, Santiago R. and Lu, Haihao and Mirrokni, Vahab},
  journal={Manufacturing \& Service Operations Management},
  volume={27},
  number={3},
  pages={720--735},
  year={2025},
  doi={10.1287/msom.2022.0212}
}

@article{FrankWolfe1956,
  author  = {Frank, Marguerite and Wolfe, Philip},
  title   = {An Algorithm for Quadratic Programming},
  journal = {Naval Research Logistics Quarterly},
  volume  = {3},
  number  = {1--2},
  pages   = {95--110},
  year    = {1956},
  doi     = {10.1002/nav.3800030109}
}

@incollection{Hannan1957,
  author    = {Hannan, James},
  title     = {Approximation to Bayes Risk in Repeated Play},
  booktitle = {Contributions to the Theory of Games, Volume III},
  editor    = {Dresher, Melvin and Tucker, Albert W. and Wolfe, Philip},
  series    = {Annals of Mathematics Studies},
  volume    = {39},
  pages     = {97--139},
  publisher = {Princeton University Press},
  address   = {Princeton, NJ},
  year      = {1957},
  doi       = {10.1515/9781400882151-006}
}

@article{HartMasColell2000,
  author  = {Hart, Sergiu and Mas-Colell, Andreu},
  title   = {A Simple Adaptive Procedure Leading to Correlated Equilibrium},
  journal = {Econometrica},
  volume  = {68},
  number  = {5},
  pages   = {1127--1150},
  year    = {2000},
  doi     = {10.1111/1468-0262.00153}
}

@article{HartMasColell2001,
  author  = {Hart, Sergiu and Mas-Colell, Andreu},
  title   = {A General Class of Adaptive Strategies},
  journal = {Journal of Economic Theory},
  volume  = {98},
  number  = {1},
  pages   = {26--54},
  year    = {2001},
  doi     = {10.1006/jeth.2000.2746}
}

@article{Spinat2002,
  author  = {Spinat, Xavier},
  title   = {A Necessary and Sufficient Condition for Approachability},
  journal = {Mathematics of Operations Research},
  volume  = {27},
  number  = {1},
  pages   = {31--44},
  year    = {2002},
  doi     = {10.1287/moor.27.1.31.333}
}

@article{Milman2006,
  author  = {Milman, Emanuel},
  title   = {Approachable Sets of Vector Payoffs in Stochastic Games},
  journal = {Games and Economic Behavior},
  volume  = {56},
  number  = {1},
  pages   = {135--147},
  year    = {2006},
  doi     = {10.1016/j.geb.2005.06.005}
}

@article{MannorTsitsiklis2009,
  author  = {Mannor, Shie and Tsitsiklis, John N.},
  title   = {Approachability in Repeated Games: Computational Aspects and a {Stackelberg} Variant},
  journal = {Games and Economic Behavior},
  volume  = {66},
  number  = {1},
  pages   = {315--325},
  year    = {2009},
  doi     = {10.1016/j.geb.2008.03.008}
}

@inproceedings{AbernethyBartlettHazan2011,
  author    = {Abernethy, Jacob and Bartlett, Peter L. and Hazan, Elad},
  title     = {Blackwell Approachability and No-Regret Learning Are Equivalent},
  booktitle = {Proceedings of the 24th Annual Conference on Learning Theory},
  series    = {Proceedings of Machine Learning Research},
  volume    = {19},
  pages     = {27--46},
  publisher = {PMLR},
  year      = {2011},
  url       = {https://proceedings.mlr.press/v19/abernethy11b.html}
}

@article{Shimkin2016,
  author  = {Shimkin, Nahum},
  title   = {An Online Convex Optimization Approach to {Blackwell}'s Approachability},
  journal = {Journal of Machine Learning Research},
  volume  = {17},
  number  = {129},
  pages   = {1--23},
  year    = {2016},
  url     = {https://jmlr.org/papers/v17/15-339.html}
}

@inproceedings{PerchetMannor2013,
  author    = {Perchet, Vianney and Mannor, Shie},
  title     = {Approachability, Fast and Slow},
  booktitle = {Proceedings of the 26th Annual Conference on Learning Theory},
  series    = {Proceedings of Machine Learning Research},
  volume    = {30},
  pages     = {474--488},
  publisher = {PMLR},
  year      = {2013},
  url       = {https://proceedings.mlr.press/v30/Perchet13.html}
}

@inproceedings{KwonPerchet2017,
  author    = {Kwon, Joon and Perchet, Vianney},
  title     = {Online Learning and {Blackwell} Approachability with Partial Monitoring: Optimal Convergence Rates},
  booktitle = {Proceedings of the 20th International Conference on Artificial Intelligence and Statistics},
  series    = {Proceedings of Machine Learning Research},
  volume    = {54},
  pages     = {604--613},
  publisher = {PMLR},
  year      = {2017},
  url       = {https://proceedings.mlr.press/v54/kwon17a.html}
}

@inproceedings{DannEtAl2025,
  author    = {Dann, Christoph and Mansour, Yishay and Mohri, Mehryar and Schneider, Jon and Sivan, Balasubramanian},
  title     = {Rate-Preserving Reductions for {Blackwell} Approachability},
  booktitle = {Proceedings of the Thirty-Eighth Conference on Learning Theory},
  series    = {Proceedings of Machine Learning Research},
  volume    = {291},
  pages     = {1380--1414},
  publisher = {PMLR},
  year      = {2025},
  url       = {https://proceedings.mlr.press/v291/dann25a.html}
}

@inproceedings{EvenDarEtAl2009,
  author    = {Even-Dar, Eyal and Kleinberg, Robert and Mannor, Shie and Mansour, Yishay},
  title     = {Online Learning for Global Cost Functions},
  booktitle = {Proceedings of the 22nd Annual Conference on Learning Theory},
  year      = {2009},
  url       = {https://www.learningtheory.org/colt2009/papers/005.pdf}
}

@article{MannorTsitsiklisYu2009,
  author  = {Mannor, Shie and Tsitsiklis, John N. and Yu, Jia Yuan},
  title   = {Online Learning with Sample Path Constraints},
  journal = {Journal of Machine Learning Research},
  volume  = {10},
  number  = {20},
  pages   = {569--590},
  year    = {2009},
  url     = {https://jmlr.org/papers/v10/mannor09a.html}
}

@article{MahdaviJinYang2012,
  author  = {Mahdavi, Mehrdad and Jin, Rong and Yang, Tianbao},
  title   = {Trading Regret for Efficiency: Online Convex Optimization with Long-Term Constraints},
  journal = {Journal of Machine Learning Research},
  volume  = {13},
  number  = {81},
  pages   = {2503--2528},
  year    = {2012},
  url     = {https://jmlr.org/papers/v13/mahdavi12a.html}
}

@article{FournierEtAl2021,
  author  = {Fournier, Ga{\"e}tan and Kuperwasser, Eden and Munk, Orin and Solan, Eilon and Weinbaum, Avishay},
  title   = {Approachability with Constraints},
  journal = {European Journal of Operational Research},
  volume  = {292},
  number  = {2},
  pages   = {687--695},
  year    = {2021},
  doi     = {10.1016/j.ejor.2020.11.013}
}

@article{Stolyar2005Gradient,
  author  = {Stolyar, Alexander L.},
  title   = {On the Asymptotic Optimality of the Gradient Scheduling Algorithm for Multiuser Throughput Allocation},
  journal = {Operations Research},
  volume  = {53},
  number  = {1},
  pages   = {12--25},
  year    = {2005},
  doi     = {10.1287/opre.1040.0156}
}

@article{Stolyar2005GPD,
  author  = {Stolyar, Alexander L.},
  title   = {Maximizing Queueing Network Utility Subject to Stability: Greedy Primal-Dual Algorithm},
  journal = {Queueing Systems},
  volume  = {50},
  number  = {4},
  pages   = {401--457},
  year    = {2005},
  doi     = {10.1007/s11134-005-1450-0}
}

@inproceedings{AndrewsQianStolyar2005,
  author    = {Andrews, Matthew and Qian, Lijun and Stolyar, Alexander L.},
  title     = {Optimal Utility Based Multi-User Throughput Allocation Subject to Throughput Constraints},
  booktitle = {Proceedings of the 24th Annual Joint Conference of the IEEE Computer and Communications Societies},
  volume    = {4},
  pages     = {2415--2424},
  year      = {2005},
  doi       = {10.1109/INFCOM.2005.1498527}
}

@article{BalseiroLuMirrokni2022,
  author  = {Balseiro, Santiago R. and Lu, Haihao and Mirrokni, Vahab},
  title   = {The Best of Many Worlds: Dual Mirror Descent for Online Allocation Problems},
  journal = {Operations Research},
  volume  = {71},
  number  = {1},
  pages   = {101--119},
  year    = {2023},
  doi     = {10.1287/opre.2021.2242}
}

@inproceedings{GaoEtAl2024,
  author    = {Gao, Wenzhi and Sun, Chunlin and Xue, Chenyu and Ye, Yinyu},
  title     = {Decoupling Learning and Decision-Making: Breaking the {$O(\sqrt{T})$} Barrier in Online Resource Allocation with First-Order Methods},
  booktitle = {Proceedings of the 41st International Conference on Machine Learning},
  series    = {Proceedings of Machine Learning Research},
  volume    = {235},
  pages     = {14859--14883},
  publisher = {PMLR},
  year      = {2024},
  url       = {https://proceedings.mlr.press/v235/gao24n.html}
}

@article{MiaoWangZhang2026,
  author  = {Miao, Sentao and Wang, Yining and Zhang, Jiawei},
  title   = {A Primal-Dual Approach Toward Resource-Constrained Revenue Management with Demand Learning and Large Action Space},
  journal = {Operations Research},
  volume  = {74},
  number  = {2},
  pages   = {825--839},
  year    = {2026},
  doi     = {10.1287/opre.2021.0483}
}

@article{bubeck2019multi,
  author  = {Bubeck, S{\'e}bastien and Devanur, Nikhil R. and Huang, Zhiyi and Niazadeh, Rad},
  title   = {Multi-Scale Online Learning: Theory and Applications to Online Auctions and Pricing},
  journal = {Journal of Machine Learning Research},
  volume  = {20},
  number  = {62},
  pages   = {1--37},
  year    = {2019},
  url     = {https://jmlr.org/papers/v20/17-498.html}
}

@article{bernstein2015response,
  author  = {Bernstein, Andrey and Shimkin, Nahum},
  title   = {Response-Based Approachability with Applications to Generalized No-Regret Problems},
  journal = {Journal of Machine Learning Research},
  volume  = {16},
  number  = {24},
  pages   = {747--773},
  year    = {2015},
  url     = {https://jmlr.org/papers/v16/bernstein15a.html}
}

@article{Nemirovski2004,
  author  = {Nemirovski, Arkadi},
  title   = {Prox-Method with Rate of Convergence {$O(1/t)$} for Variational Inequalities with Lipschitz Continuous Monotone Operators and Smooth Convex--Concave Saddle Point Problems},
  journal = {SIAM Journal on Optimization},
  volume  = {15},
  number  = {1},
  pages   = {229--251},
  year    = {2004},
  doi     = {10.1137/S1052623403425629}
}

@article{JuditskyNemirovskiTauvel2011,
  author  = {Juditsky, Anatoli and Nemirovski, Arkadi and Tauvel, Claire},
  title   = {Solving Variational Inequalities with Stochastic {Mirror-Prox} Algorithm},
  journal = {Stochastic Systems},
  volume  = {1},
  number  = {1},
  pages   = {17--58},
  year    = {2011},
  doi     = {10.1287/10-SSY011}
}

@inproceedings{KarmarkarOCarrollSidford2025,
  author    = {Karmarkar, Ishani and O'Carroll, Liam and Sidford, Aaron},
  title     = {Solving Zero-Sum Games with Fewer Matrix-Vector Products},
  booktitle = {2025 IEEE 66th Annual Symposium on Foundations of Computer Science (FOCS)},
  pages     = {2381--2391},
  year      = {2025},
  doi       = {10.1109/FOCS63196.2025.00125}
}

@book{Hazan2022OCO,
  author    = {Hazan, Elad},
  title     = {Introduction to Online Convex Optimization},
  edition   = {Second},
  publisher = {MIT Press},
  year      = {2022},
  isbn      = {9780262046985}
}

@book{Rockafellar1970,
  author    = {Rockafellar, R. Tyrrell},
  title     = {Convex Analysis},
  publisher = {Princeton University Press},
  address   = {Princeton, NJ},
  year      = {1970}
}

\end{document}